%% file: main.tex
\documentclass[10pt,twocolumn,letterpaper]{article}

\usepackage[pagenumbers]{cvpr} %

\input{preamble}

\input{macros}

\definecolor{cvprblue}{rgb}{0.21,0.49,0.74}
\usepackage[pagebackref,breaklinks,colorlinks,allcolors=cvprblue]{hyperref}

\def\confName{CVPR}
\def\confYear{2027}

\title{Act by Drawing: Robot Actions as Pixels for World Action Models}

\author{
Runzhong Huang$^{1,2,*}$\quad
Jiayi Su$^{2,5,*}$\quad
Xiaoqian Cheng$^{2,3,6,*}$\quad
Mi Yan$^{1,2}$\quad
Shengliang Deng$^{2,4}$\\[2pt]
Xiaoguang Zhao$^{5,\dagger}$\quad
Zhizheng Zhang$^{2,\dagger}$\quad
He Wang$^{1,2,\dagger}$\\[6pt]
{\normalsize $^{1}$Peking University\quad
$^{2}$Galbot\quad
$^{3}$University of Science and Technology of China}\\
{\normalsize $^{4}$The University of Hong Kong\quad
$^{5}$Institute of Automation, Chinese Academy of Sciences\quad
$^{6}$Zhongguancun Academy}\\[2pt]
{\small $^{*}$Equal contribution.\quad $^{\dagger}$Corresponding authors.}
}

\begin{document}
\maketitle
\input{fig/teaser}
\input{sec/0_abstract}

\input{sec/1_intro}
\input{sec/2_related}

\input{sec/3_method}

\input{sec/4_experiments}

\input{sec/5_analysis}
\input{sec/6_conclusion}

{
    \small
    \bibliographystyle{ieeenat_fullname}
    \bibliography{main}
}

\input{sec/X_suppl}

\end{document}

%% file: preamble.tex
\usepackage{iftex}
\ifXeTeX\usepackage{fontspec}\fi
\ifLuaTeX\usepackage{fontspec}\fi

\usepackage{cuted} %

\usepackage{currfile} %

\usepackage{caption} %

%% file: macros.tex
\usepackage{booktabs}
\usepackage{multirow}
\usepackage{amsmath,amssymb}
\usepackage{xspace}

\newcommand{\panel}{action panel\xspace}

\newcommand{\pizerofive}{$\pi_{0.5}$\xspace}
\newcommand{\liberoplus}{LIBERO-Plus\xspace}

\newcommand{\pending}[1]{\textbf{\color{orange}[pending: #1]}}

\newcommand{\pendingfig}[4]{\IfFileExists{#1}{\includegraphics[width=#2]{#1}}{\fbox{\parbox[c][#3][c]{\dimexpr #2-2\fboxsep-2\fboxrule\relax}{\centering\pending{figure: #4}}}}}

%% file: fig/teaser.tex
\begin{strip}
\centering
\includegraphics[width=\linewidth]{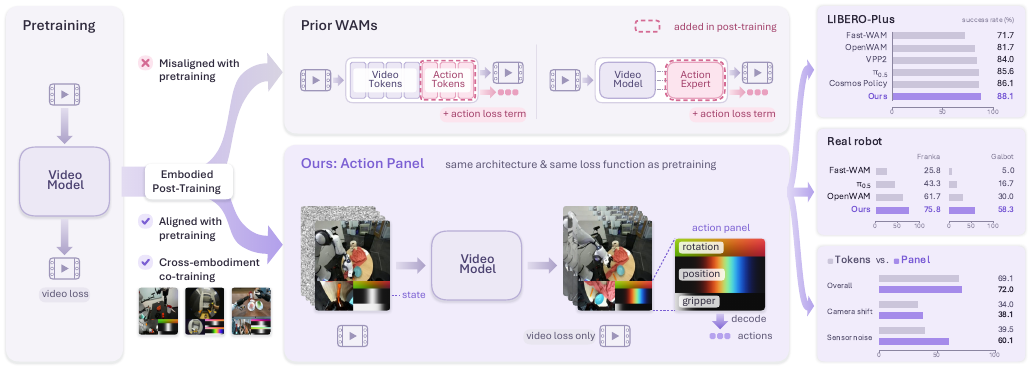}
\captionsetup{hypcap=false}
\captionof{figure}{\textbf{Act by drawing.} Embodied post-training turns a pretrained video model (left) into a robot policy. Existing WAMs add action tokens or an action expert (dashed boxes) and an action loss, so post-training departs from pretraining (top). Our \panel draws the end-effector rotation, position and gripper state as pixels in the video canvas, keeping the video model and its video loss unchanged and co-training different embodiments as plain video (bottom). \emph{Right:} success rates (\%) on \liberoplus (\cref{tab:main}), on six Franka and three Galbot real-robot tasks (\cref{tab:real}), and of token-only OpenWAM~\cite{openwam2026alpha} vs.\ our panel on the full \liberoplus (\cref{tab:tokens}).}
\captionsetup{hypcap=true}
\label{fig:teaser}%
\end{strip}

%% file: sec/0_abstract.tex
\begin{abstract}
Existing World Action Models (WAMs) adapt pretrained video generators to robot control by attaching separate action modules or action tokens during embodied post-training.
Because low-level states and actions lie outside the pixel space, these designs break modality consistency with video pretraining, introduce unpretrained parameters, and tie the policy to a specific embodiment.
We formulate robot control as \emph{pure video generation} and introduce the \emph{\panel}, a canonical image tile inside the video canvas that renders current proprioceptive states in conditioning frames and future 6-DoF end-effector poses in predicted frames.
Representing both observations and actions as pixels keeps the pretrained video generator intact without separate action modules or non-visual losses, allowing actions to be decoded analytically from generated frames.
The \panel partitions the tile into 3 patch-aligned spatial bands in a canonical robot coordinate frame, surviving video autoencoder compression with millimeter-level accuracy while unifying single-arm, bimanual, and handheld embodiments under a single video objective.
Through embodied post-training across 9 heterogeneous manipulation datasets on a Wan2.2-5B backbone, our panel-only model reaches 88.1\% on LIBERO-Plus, 75.8\% across 6 real-world Franka tasks, and 58.3\% across 3 bimanual Galbot tasks, outperforming the OpenWAM baseline (+6.4, +14.2, and +28.3) as well as prior VLA and WAM methods.
Notably, in a held-out-skill study on FLUX~3, the panel nearly doubles the closed-loop success of native action tokens trained on the same data.
\end{abstract}

%% file: sec/1_intro.tex
\section{Introduction}
\label{sec:intro}

Foundation models in vision and language rely on modality consistency between pretraining and post-training, sharing a unified input-output space so downstream tasks directly inherit pretrained priors.
In robotics, Vision-Language-Action models (VLAs)~\cite{kim2024openvla,black2024pi0,pi2025pi05} and World Action Models (WAMs)~\cite{du2023unipi,hu2024vpp,kim2026cosmospolicy,ye2026dreamzero,bfl2026flux3action} seek to transfer web-scale priors to manipulation, with WAMs leveraging video generators to model physical dynamics.
However, adapting these backbones during embodied post-training breaks modality consistency.
To process proprioception and output control, existing methods introduce non-visual modalities absent from pretraining, such as discrete or continuous action tokens~\cite{kim2024openvla,ye2026dreamzero,bfl2026flux3action} or separate action experts~\cite{black2024pi0,openwam2026alpha}.
Because low-level state and action vectors differ fundamentally from pixels, these newly added pathways must be learned from robot data and draw on pretrained video priors only indirectly.
Furthermore, because action spaces vary across robot morphologies, such action modules hinder unified co-training across heterogeneous datasets.

This raises a fundamental question: \emph{How can we design an action representation that aligns embodied post-training with the foundation model's pretraining paradigm, requiring neither extra modality supervision nor architectural modifications?}
For a video generation model, the native modality is pixels.
We therefore formulate robot control as \emph{pure video generation} and introduce the \emph{\panel} (\cref{fig:teaser}), a small canonical tile inside the video canvas that renders the end-effector pose (orientation, position, and gripper opening) as RGB pixels alongside the camera views at every timestep.
Conditioned on the current observation and the rendered proprioceptive panel, the video model jointly predicts future scene frames and future action panels in one generation rollout, from which 6-DoF actions are decoded analytically.
To survive lossy video autoencoder compression, we structure the panel into 3 patch-aligned spatial bands in a canonical robot coordinate frame, achieving millimeter-level reconstruction accuracy.
Because both observations and control are represented as pixels, our panel-only model keeps the pretrained video generator unmodified and unifies single-arm robots, bimanual platforms, and handheld grippers under the native video training objective.

We evaluate our panel-only model on LIBERO-Plus in simulation and in the real world across 6 single-arm Franka tasks in the DROID setting and 3 bimanual Galbot tasks.
Our model reaches 88.1\% on LIBERO-Plus, 75.8\% on Franka, and 58.3\% on Galbot, outperforming prior VLA and WAM baselines as well as OpenWAM (+6.4, +14.2, and +28.3), which attaches an action module to the same video backbone.
Moreover, in a held-out skill study comparing our panel representation directly against action tokens, the panel nearly doubles the closed-loop success of action tokens trained on the same data and generalizes better to a held-out manipulation skill.

In summary, our contributions are threefold:
\begin{itemize}
\item We propose the \emph{\panel}, a 3-band pixel representation that encodes robot states and 6-DoF actions inside the video canvas and survives video autoencoder compression with millimeter accuracy.
\item By representing both observations and control as pixels, we align embodied post-training with video pretraining without extra action modules or non-visual losses, unifying 9 heterogeneous robot and handheld datasets.
\item Experiments on LIBERO-Plus, 9 real-world Franka and Galbot tasks, and a held-out skill study show that our panel-only model outperforms state-of-the-art baselines and nearly doubles the closed-loop success of action tokens at the same training budget.
\end{itemize}

%% file: sec/2_related.tex
\section{Related Work}
\label{sec:related}

\subsection{World Action Models.}

Unlike VLAs built on static image-text backbones~\cite{brohan2023rt2,kim2024openvla,black2024pi0,pi2025pi05}, World Action Models (WAMs) leverage pretrained video generators to model physical dynamics for robot control~\cite{du2023unipi,hu2024vpp}.
Early methods extract actions from generated frames via inverse dynamics~\cite{du2023unipi,ko2024avdc} or pass video features to a policy head~\cite{wu2024gr1,hu2024vpp}, whereas recent WAMs jointly denoise future observations and actions within a shared backbone~\cite{zhu2025uwm,li2025uva,ye2026dreamzero,openwam2026alpha,bfl2026flux3action,lyu2026lda,zheng2026dualwam}.
Despite their effectiveness, existing WAMs introduce non-pixel modalities during embodied post-training, encoding states and actions as discrete tokens~\cite{ye2026dreamzero,bfl2026flux3action}, extra latent frames~\cite{kim2026cosmospolicy}, or outputs of a separate action expert~\cite{openwam2026alpha,li2026lingbotva,liu2026r2wam}.
In contrast, our work renders both states and actions directly into the video canvas, keeping embodied post-training fully aligned with video pretraining without additional modules or non-visual losses.

\subsection{Heterogeneous Embodiment Co-Training.}

Scaling generalist policies across diverse datasets~\cite{oxe2024,khazatsky2024droid,fang2024rh20t,agibotworld2025,wu2025robomind,jiang2025galaxea,tian2026interndata,chi2024umi,liu2025fastumi100k} requires reconciling mismatched state and action spaces across single-arm, bimanual, and handheld platforms.
Existing methods typically pad action vectors to a fixed dimension~\cite{black2024pi0,pi2025pi05}, define a physically indexed action vector with masked slots~\cite{liu2025rdt,openwam2026alpha,li2026lingbotva,lyu2026lda}, or attach embodiment-specific heads to a shared trunk~\cite{ghosh2024octo,doshi2025crossformer,wang2024hpt,nvidia2025gr00tn1}.
Other approaches bridge embodiment gaps via soft prompts~\cite{zheng2026xvla}, action tokenizers~\cite{pertsch2025fast,zheng2025uniact}, or latent actions~\cite{ye2025lapa,chen2025moto,bu2025univla}.
In contrast, our \panel maps any embodiment with an end-effector pose into a unified canonical pixel tile under a single video objective.

\subsection{Generative Pixel Representations.}

Recent computer vision works reformulate perception and reasoning as pixel generation so that downstream tasks directly share the pretraining interface~\cite{bar2022visual,wang2023painter,ke2024marigold}.
Notably, pretrained image and video generators can act as generalist learners and zero-shot reasoners when structured outputs are parameterized as RGB images or video frames~\cite{wiedemer2025video,gabeur2026image,wang2026genception}.
In robotics, visual representations such as trajectory sketches~\cite{gu2023rttrajectory}, point tracks~\cite{wen2023atm}, rendered grippers~\cite{khansari2020actionimage,vosylius2024render}, and joint spheres~\cite{shridhar2024genima} have been used as conditioning plans for separate controllers.
Closest to our work, Action Images~\cite{zhen2026actionimages} projects 2D keypoint heatmaps onto each camera view and recovers 3D actions via calibrated multi-view triangulation.
Instead, our \panel encodes full 6-DoF trajectories inside a dedicated canonical tile of the standard RGB canvas, keeping the video generator unmodified.

%% file: sec/3_method.tex
\section{Method}
\label{sec:method}

\begin{figure*}[t]
\centering
\includegraphics[width=\linewidth]{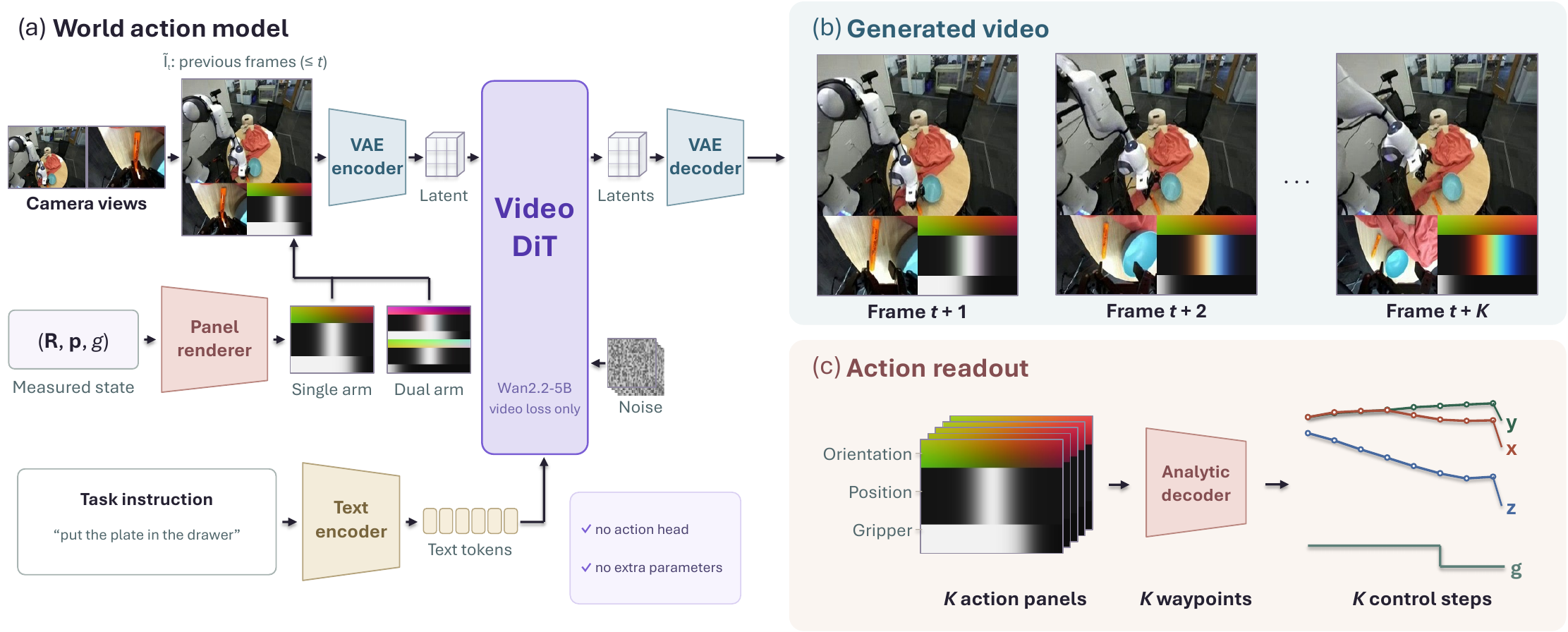}
\caption{\textbf{Overview of our panel-only WAM.} \emph{(a) World action model.} The panel renderer $\mathcal{R}$ encodes the measured end-effector pose and gripper state into a canonical pixel tile for 1 or 2 arms. The video backbone $f_\theta$ conditions on the composite conditioning frame $\tilde{I}_t$---combining this tile with the camera views---and on the task instruction $c$. \emph{(b) Generated video.} The model predicts $K$ future composite frames $\hat{I}_{t+1:t+K}$, each containing the future camera views and a rendered action panel. \emph{(c) Action readout.} An analytical decoder $\mathcal{D}$ extracts orientation, position, and gripper state directly from the generated panels to recover the action trajectory $\hat{\mathbf{a}}_{t+1:t+K}$.}
\label{fig:method}
\end{figure*}

\subsection{Preliminaries}
\label{sec:method:prelim}
Autoregressive video models extend image-to-video generation to continuous rollouts via \emph{teacher forcing}: at step $t$, the backbone $f_\theta$ conditions on a clean ground-truth prefix $I_{\le t}$ and instruction $c$ to predict the next frame chunk $I_{t+1:t+K}$, minimizing the video loss:
\begin{equation}
\mathcal{L}_{\text{video-pre}}(\theta) = \mathcal{L}_{\text{video}}\big(f_\theta(I_{t+1:t+K} \mid I_{\le t}, c)\big).
\label{eq:video_pretrain}
\end{equation}

While teacher forcing causes exposure bias in open-loop video rollouts~\cite{chen2024diffusionforcing,huang2025selfforcing}, robot control naturally matches this regime~\cite{li2026lingbotva}: after executing each chunk, the policy observes the true environment frames $I_{\le t}$ to predict the next chunk.
However, control also requires conditioning on proprioceptive states $\mathbf{s}_{\le t}$ and predicting actions $\mathbf{a}_{t+1:t+K}$.
Because states and actions are not pixels, existing WAMs alter the video backbone during embodied post-training---either by appending state and action tokens~\cite{kim2026cosmospolicy,ye2026dreamzero,bfl2026flux3action} or by attaching a separate action expert~\cite{openwam2026alpha,li2026lingbotva,zheng2026dualwam}---and optimize a hybrid objective with newly added parameters $\phi$:
\begin{equation}
\begin{aligned}
\mathcal{L}_{\text{WAM}}(\theta, \phi) &= \mathcal{L}_{\text{video}}\big(f_\theta(I_{t+1:t+K} \mid I_{\le t}, c)\big) \\
&\quad + \lambda \, \mathcal{L}_{\text{action}}\big(\mathbf{a}_{t+1:t+K} \mid I_{\le t}, \mathbf{s}_{\le t}, c;\, \theta, \phi\big).
\end{aligned}
\label{eq:wam_hybrid}
\end{equation}
Comparing \cref{eq:video_pretrain,eq:wam_hybrid} exposes the gap between video pretraining and embodied post-training: existing WAMs introduce unpretrained parameters $\phi$, non-visual inputs $\mathbf{s}_{\le t}$, and extra supervision $\mathcal{L}_{\text{action}}$.

\subsection{Pure-Video Control via the Action Panel}
\label{sec:method:paneltrain}
To align embodied post-training with video pretraining, we represent both proprioceptive states and future actions as pixels inside the video canvas (\cref{fig:method}).
At each step $k$, we express the robot's state $\mathbf{s}_k$ or target action $\mathbf{a}_k$ in a canonical robot coordinate frame as a 6-DoF end-effector pose and normalized gripper opening $(\mathbf{R}_k, \mathbf{p}_k, g_k) \in \mathrm{SO}(3)\times\mathbb{R}^3\times[0,1]$, where $\mathbf{R}_k$ and $\mathbf{p}_k$ denote the 3D orientation and position.
Let $\mathcal{R}: \mathrm{SO}(3)\times\mathbb{R}^3\times[0,1] \to [0,1]^{h\times w\times 3}$ be a deterministic renderer that maps each pose tuple into an $h\times w$ RGB tile, termed the \emph{\panel}, and let $\mathcal{D}$ be its analytical inverse decoder.
For every video frame, we spatially tile the multi-view camera observations $I$ with the rendered panel into a single composite canvas:
\begin{equation}
\begin{aligned}
\tilde{I}_n &= \mathrm{Canvas}\big(I_n,\, \mathcal{R}(\mathbf{s}_n)\big), && n \le t, \\
\tilde{I}_{t+k} &= \mathrm{Canvas}\big(I_{t+k},\, \mathcal{R}(\mathbf{a}_{t+k})\big), && k \in \{1,\ldots,K\},
\end{aligned}
\label{eq:canvas}
\end{equation}
where $\mathrm{Canvas}(\cdot,\cdot)$ places the camera views and the panel into designated non-overlapping regions of the pixel grid.
Specifically, conditioning frames $\tilde{I}_{\le t}$ embed the measured proprioceptive poses $\mathcal{R}(\mathbf{s}_{\le t})$ to ground the current robot configuration, whereas future frames $\tilde{I}_{t+1:t+K}$ embed the commanded target poses $\mathcal{R}(\mathbf{a}_{t+1:t+K})$ when command logs are available (or the future measured poses otherwise; see \cref{sec:limitations}), preventing low-level controller tracking lag from truncating terminal actions such as gripper release.

\paragraph{Training and inference.}
With states and actions embedded in $\tilde{I}$, we remove all additional action parameters $\phi$ and train our panel-only model using the native video objective alone:
\begin{equation}
\mathcal{L}_{\text{ours}}(\theta) = \mathcal{L}_{\text{video}}\big(f_\theta(\tilde{I}_{t+1:t+K} \mid \tilde{I}_{\le t}, c)\big),
\label{eq:panel_loss}
\end{equation}
which matches the pretraining objective in \cref{eq:video_pretrain}.
At inference, we construct $\tilde{I}_{\le t}$ from the latest camera views and measured state, generate $K$ future composite frames $\hat{I}_{t+1:t+K}$ from $f_\theta$, and decode the predicted panel in each frame via $\hat{\mathbf{a}}_{t+k} = \mathcal{D}(\hat{I}_{t+k}^{\text{panel}})$, which is tracked via operational-space control or inverse kinematics (see supplementary material).

\subsection{Action Panel Representation}
\label{sec:method:panel}

\paragraph{Canonical coordinate frame.}
All poses $(\mathbf{R}_k, \mathbf{p}_k, g_k)$ are expressed in a right-handed canonical robot coordinate convention ($x$ forward, $y$ left, $z$ up; tool $z$ along the approach axis and $y$ along the finger-closing axis), anchored either at the robot base frame or at the initial end-effector frame of the prediction window (naturally accommodating mobile and handheld platforms without a fixed base), with gripper width normalized to $g_k \in [0,1]$.
Single-arm robots, bimanual platforms (using 2 vertically stacked half-height sub-panels), and handheld grippers all map to this shared tile format, enabling unified multi-dataset co-training under \cref{eq:panel_loss} without per-embodiment action heads or action padding.

\begin{figure}[t]
\centering
\includegraphics[width=0.72\columnwidth]{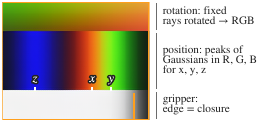}
\caption{\textbf{3-band structure of the \panel.} The panel tile is partitioned into 3 patch-aligned horizontal bands: \emph{top}, the orientation band encoding $\mathbf{R}_k \in \mathrm{SO}(3)$ via rotated virtual camera rays; \emph{middle}, the position band encoding normalized $(x, y, z)$ coordinates as the horizontal peak locations (marked by white ticks) of 1D Gaussian profiles in the R, G, and B channels; \emph{bottom}, the gripper band encoding closure ($1 - g_k$) as the center (marked by the orange line) of a horizontal grayscale sigmoid step.}
\label{fig:bands_detail}
\end{figure}

\paragraph{3-band spatial encoding.}
Encoding continuous poses as uniform color patches or sparse keypoints is sensitive to video autoencoder (VAE) compression, brightness shifts, and spatial blurring.
To ensure millimeter-level precision, $\mathcal{R}$ partitions the $h\times w$ tile into 3 horizontal bands aligned with the VAE/DiT patch grid (\cref{fig:bands_detail}), spreading each pose component smoothly across the full tile width $w$:
\begin{itemize}
\item \textbf{Orientation band ($\mathbf{R}_k \in \mathrm{SO}(3)$):}
Each pixel $(u,v)$ in the top band stores a fixed unit ray $\mathbf{r}_{u,v} \in \mathbb{S}^2$ from a canonical virtual pinhole camera---forming a non-collinear ray field that uniquely determines 3D rotation---and is colored by rotating the ray with $\mathbf{R}_k$:
\begin{equation}
\mathbf{c}_{u,v}^{\text{rot}} = \frac{1}{2}\big(\mathbf{R}_k \mathbf{r}_{u,v} + \mathbf{1}\big) \in [0,1]^3.
\label{eq:band_rot}
\end{equation}
Given generated pixel colors $\hat{\mathbf{c}}_{u,v}^{\text{rot}}$, the decoder $\mathcal{D}$ maps them back to 3D direction vectors $\hat{\mathbf{d}}_{u,v} = 2\hat{\mathbf{c}}_{u,v}^{\text{rot}} - \mathbf{1} \in [-1,1]^3$ and recovers $\hat{\mathbf{R}}_k$ in closed form via iteratively reweighted orthogonal Procrustes (SVD):
\begin{equation}
\hat{\mathbf{R}}_k = \arg\min_{\mathbf{R}\in\mathrm{SO}(3)} \sum_{u,v} w_{u,v} \big\lVert \hat{\mathbf{d}}_{u,v} - \mathbf{R}\mathbf{r}_{u,v} \big\rVert_2^2,
\label{eq:decode_rot}
\end{equation}
where the Huber-style weights $w_{u,v}$ are updated iteratively from point-wise residuals to suppress boundary pixels corrupted by VAE reconstruction.

\item \textbf{Position band ($\mathbf{p}_k \in \mathbb{R}^3$):}
Each coordinate $p_{k,c}$ ($c \in \{x,y,z\}$) is normalized within workspace bounds to $\bar{p}_{k,c} \in [0,1]$ and mapped to a horizontal peak center $\mu_c = w(0.15 + 0.7\bar{p}_{k,c})$.
The R, G, and B channels of the middle band render wide 1D horizontal Gaussian profiles repeated across all rows $v$:
\begin{equation}
c_{u,v,c}^{\text{pos}} = \alpha_p + \beta_p \exp\!\left(-\frac{(u - \mu_c)^2}{2\sigma^2}\right), \quad c \in \{x,y,z\},
\label{eq:band_pos}
\end{equation}
with fixed baseline $\alpha_p$, amplitude $\beta_p$, and width $\sigma$.
At decoding, $\mathcal{D}$ takes the vertical median across rows to filter out localized pixel noise, fits \cref{eq:band_pos} via robust soft-$\ell_1$ least squares with $(\mu_c, \sigma, \alpha_p, \beta_p)$ as free parameters, and inverts $\hat{\mu}_c$ to recover $\hat{\mathbf{p}}_k$ invariant to VAE spatial blurring and global color shifts.

\item \textbf{Gripper band ($g_k \in [0,1]$):}
The bottom band encodes gripper closure ($1 - g_k$) as a horizontal grayscale sigmoid step centered at $\mu_g = w\big(0.10 + 0.80(1 - g_k)\big)$ with step width $\tau$ and intensity bounds $(\alpha_g, \beta_g)$:
\begin{equation}
\mathbf{c}_{u,v}^{\text{grip}} = \alpha_g + \beta_g \operatorname{sigmoid}\!\left(-\frac{u - \mu_g}{\tau}\right)\mathbf{1},
\label{eq:band_grip}
\end{equation}
which $\mathcal{D}$ decodes for $\hat{g}_k \in [0,1]$ via 1D robust curve fitting over the row-median profile.
\end{itemize}

\paragraph{Residual gating and canvas instantiation.}
Because the decoder $\mathcal{D}$ solves over-determined geometric fits across hundreds of pixels per band, the fitting residuals provide a built-in confidence measure without learned parameters.
Generated frames whose Procrustes root-mean-square residual or 1D curve-fitting residual exceeds a fixed threshold are flagged invalid and skipped during trajectory execution (see supplementary material).
Across 9 datasets, passing ground-truth panels through the Wan2.2 VAE yields a mean round-trip error of only 1.1--4.3\,mm in position, $0.6^\circ\text{--}2.0^\circ$ in rotation, and $\le 0.002$ in gripper opening (see supplementary material).
Moreover, the 3-band tile adapts seamlessly to different video backbones: on Wan2.2-5B~\cite{wan2025}, it occupies the bottom-right $128\times 160$ tile of the canvas with band heights of $32/64/32$ rows aligned to $32\times 32$ DiT patches ($16/32/16$ rows per sub-panel aligned to the $16\times 16$ VAE latent grid for bimanual platforms); on FLUX~3~\cite{bfl2026flux3action}, it is transposed into a vertical 3-band strip inside the right-hand padding column (see supplementary material).

%% file: sec/4_experiments.tex
\section{Experiments}
\label{sec:exp}

\subsection{Experimental Setup}
\label{sec:exp:setup}

\paragraph{Embodied post-training and implementation.}
We build our panel-only model on the pretrained Wan2.2-5B video generator~\cite{wan2025}, rendering multi-view camera observations and the \panel into a composite RGB canvas and training the unmodified backbone with the video flow-matching loss alone.
During embodied post-training, we first co-train our model across 9 heterogeneous manipulation datasets totaling over 4,200 hours of trajectory data (4,243 cleaned hours): DROID~\cite{khazatsky2024droid}, FastUMI~\cite{liu2025fastumi100k}, AgiBot World~\cite{agibotworld2025}, InternData-A1~\cite{tian2026interndata}, Galaxea~\cite{jiang2025galaxea}, RH20T~\cite{fang2024rh20t}, and 3 RoboMIND subsets~\cite{wu2025robomind} (see supplementary material for mixture details), followed by downstream fine-tuning on target evaluation tasks.
We additionally evaluate our representation on FLUX~3, the video backbone of FLUX~3 Action~\cite{bfl2026flux3action}, in \cref{sec:disc:skills}.

\paragraph{Benchmarks and baselines.}
We evaluate on \textbf{LIBERO-Plus}~\cite{liberoplus2025} in simulation (10,030 perturbed tasks across 7 visual and physical perturbation families; paired comparisons use a 1,003-task shard), as well as in the real world across \textbf{6 single-arm Franka tasks} in the DROID setting and \textbf{3 bimanual Galbot tasks} (\cref{sec:exp:real}).
We compare our panel-only model against the following baselines:
\begin{itemize}
\item \textbf{OpenWAM}~\cite{openwam2026alpha}: our controlled baseline on the same Wan2.2-5B backbone and embodied post-training setup, which attaches a proprioceptive state encoder and an action module trained with an additional action flow-matching loss.
\item \textbf{Cosmos Policy}~\cite{kim2026cosmospolicy}, \textbf{VPP2}~\cite{guo2026vpp2}, and \textbf{Fast-WAM}~\cite{yuan2026fastwam}: state-of-the-art World Action Models built on video generation backbones that predict actions via latent action frames or separate policy heads.
\item \textbf{\pizerofive}~\cite{pi2025pi05} and \textbf{starVLA}~\cite{starvla2025}: generalist Vision-Language-Action (VLA) policies built on pretrained vision-language backbones.
\end{itemize}

\subsection{Simulation Evaluation}
\label{sec:exp:sim}

\begin{table}[t]
\centering\small
\setlength{\tabcolsep}{10pt}
\begin{tabular}{lc}
\toprule
Model & LIBERO-Plus (\%) \\
\midrule
Fast-WAM~\cite{yuan2026fastwam} & 71.7 \\
VPP2~\cite{guo2026vpp2} & 84.0 \\
\pizerofive~\cite{pi2025pi05} & 85.6 \\
Cosmos Policy~\cite{kim2026cosmospolicy} & 86.1 \\
OpenWAM~\cite{openwam2026alpha} & 81.7 \\
\midrule
\textbf{Ours (Panel-Only)} & \textbf{88.1} \\
\bottomrule
\end{tabular}
\caption{\textbf{LIBERO-Plus evaluation} (1,003-task shard with standard task instructions, success rate \%). All baselines were evaluated by us with their official checkpoints under the same protocol.}
\label{tab:main}
\end{table}

\paragraph{LIBERO-Plus.}
LIBERO-Plus evaluates policy robustness across 7 perturbation families: camera viewpoint, sensor noise, lighting, background, robot initial state, object layout, and language.
As shown in \cref{tab:main}, prior VLA and WAM baselines reach up to 85.6\% (\pizerofive) and 86.1\% (Cosmos Policy).
On the same Wan2.2-5B backbone and embodied post-training data, OpenWAM achieves 81.7\%, whereas our panel-only model reaches \textbf{88.1\%} (+6.4 over OpenWAM, +2.5 over \pizerofive, +4.1 over VPP2, and +2.0 over Cosmos Policy), and 88.3\% across the full 10,030-task benchmark, confirming that aligning embodied post-training with the native video objective strengthens visual and physical robustness.

\begin{figure*}[t]
\centering
\includegraphics[width=\linewidth]{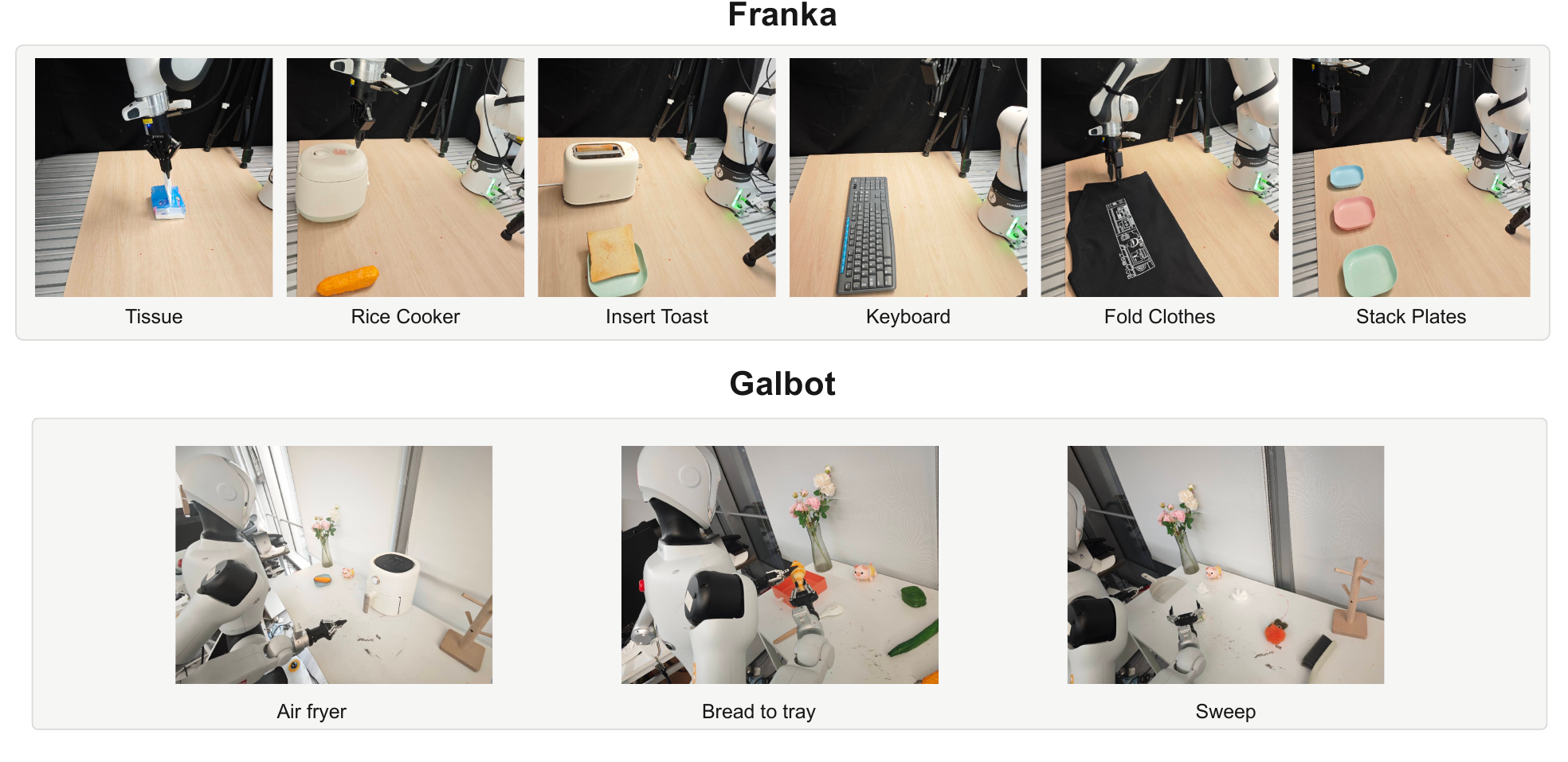}
\caption{\textbf{Real-world evaluation setups.} 6 single-arm manipulation tasks on the Franka platform in the DROID setting (tissue, rice cooker, bread, keyboard, fold clothes, and stack plates) and 3 bimanual tasks on the Galbot platform (air fryer, bread to tray, and sweep).}
\label{fig:rollouts}
\end{figure*}

\subsection{Real-World Evaluation}
\label{sec:exp:real}
\paragraph{Setup and protocol.}
We evaluate real-world manipulation on a single-arm \textbf{Franka} in the DROID setting~\cite{khazatsky2024droid} across \textbf{6 tabletop tasks} (\cref{fig:rollouts}), and on a bimanual \textbf{Galbot} platform across \textbf{3 dual-arm tasks}:
\begin{itemize}
\item \textbf{Franka (6 single-arm tasks)}: (1)~\emph{Tissue}, pulling a sheet from a tissue pack; (2)~\emph{Plates}, stacking two side plates onto a center plate; (3)~\emph{Bread}, inserting a slice of bread upright into a narrow toaster slot; (4)~\emph{Rice cooker}, closing the lid and pressing the start button; (5)~\emph{Keyboard}, pressing a target key accurately; and (6)~\emph{Fold clothes}, grasping and folding a cloth on the table.
\item \textbf{Galbot (3 bimanual tasks)}: (1)~\emph{Air fryer}, opening an air fryer, placing a carrot inside, and closing the drawer; (2)~\emph{Bread to tray}, handing a piece of bread from the right arm to the left arm and placing it onto a tray; and (3)~\emph{Sweep}, coordinating a hand brush and a dustpan to sweep four objects into the dustpan.
\end{itemize}
For each platform, all compared policies are fine-tuned on the same teleoperated task demonstrations and evaluated for 20 trials per task over matched initial object placements from the same home pose (see supplementary material for hardware and deployment details).

\begin{table*}[t]
\centering
\footnotesize
\setlength{\tabcolsep}{2pt}
\begin{tabular*}{\textwidth}{@{\extracolsep{\fill}}lrrrrrrrrrrr@{}}
\toprule
 & \multicolumn{7}{c}{Franka (single-arm)} & \multicolumn{4}{c}{Galbot (bimanual)} \\
\cmidrule(lr){2-8}\cmidrule(lr){9-12}
Model & Tissue & Plates & Bread & Rice cooker & Keyboard & Fold clothes & Mean & Air fryer & Bread to tray & Sweep & Mean \\
\midrule
Fast-WAM~\cite{yuan2026fastwam} & 30 & 15 & 20 & 20 & 5 & 65 & 25.8 & 5 & 10 & 0 & 5.0 \\
starVLA~\cite{starvla2025} & 60 & 20 & 30 & 0 & 0 & 50 & 26.7 & 0 & 5 & 0 & 1.7 \\
\pizerofive~\cite{pi2025pi05} & 30 & 85 & 50 & 35 & 30 & 30 & 43.3 & 10 & 40 & 0 & 16.7 \\
OpenWAM~\cite{openwam2026alpha} & \textbf{100} & 75 & 65 & 35 & 20 & 75 & 61.7 & 40 & 45 & 5 & 30.0 \\
\midrule
\textbf{Ours (Panel-Only)} & \textbf{100} & \textbf{100} & \textbf{75} & \textbf{50} & \textbf{50} & \textbf{80} & \textbf{75.8} & \textbf{65} & \textbf{100} & \textbf{10} & \textbf{58.3} \\
\bottomrule
\end{tabular*}
\caption{\textbf{Real-world success rates} (\%, 20 trials per task) on 6 single-arm Franka tasks and 3 bimanual Galbot tasks.}
\label{tab:real}
\end{table*}

\paragraph{Results.}
\Cref{tab:real} reports real-world success rates across all 9 manipulation tasks on Franka and Galbot (\cref{fig:rollouts}).
On the 6 single-arm Franka tasks, our panel-only model achieves the highest success rate on every task, averaging \textbf{75.8\%} and outperforming OpenWAM (+14.2), \pizerofive (+32.5), starVLA (+49.2), and Fast-WAM (+50.0), with the largest gains on precision-critical Keyboard (+30.0 over OpenWAM) and Plates (+25.0).
On the 3 bimanual Galbot tasks, our model again leads on every task, averaging \textbf{58.3\%} against 30.0\% for OpenWAM (+28.3), 16.7\% for \pizerofive (+41.7), 5.0\% for Fast-WAM, and 1.7\% for starVLA.
Notably, our model succeeds in all 20 trials (100\%) on Bread to tray (+55.0 over OpenWAM), which requires a bimanual handover between the two arms, and reaches 65.0\% on the multi-stage Air fryer task (+25.0 over OpenWAM), while Sweep remains challenging for all methods (at most 10\%).

\subsection{Ablation Studies}
\label{sec:exp:ablation}

\begin{table}[t]
\centering\small
\setlength{\tabcolsep}{5pt}
\begin{tabular}{lccc}
\toprule
Variant & Total & Camera & Noise \\
\midrule
OpenWAM (Tokens Only)~\cite{openwam2026alpha} & 69.1 & 34.0 & 39.5 \\
Joint (Token Readout) & 68.6 & 30.5 & 42.7 \\
Joint (Panel Readout) & 68.4 & 29.2 & 46.2 \\
\textbf{Ours (Panel-Only)} & \textbf{72.0} & \textbf{38.1} & \textbf{60.1} \\
\bottomrule
\end{tabular}
\caption{\textbf{Ablation on training paradigm and action readout} (full 10,030-task LIBERO-Plus suite with default raw prompts, success rate \%).}
\label{tab:tokens}
\end{table}

\paragraph{Training paradigm and action readout.}
Our full-suite ablations in \cref{tab:tokens,tab:design_main} evaluate the 10,030-task LIBERO-Plus benchmark using its default raw prompt strings.
To isolate the effect of removing non-visual action supervision, we compare 4 training and readout variants on the same Wan2.2-5B backbone (\cref{tab:tokens}):
\begin{itemize}
\item \textbf{OpenWAM (Tokens Only)}: trains a separate proprioceptive encoder and action module with an action loss, without rendering the panel.
\item \textbf{Joint (Token Readout)}: jointly supervises both the \panel and the action module, decoding actions from the action module at inference.
\item \textbf{Joint (Panel Readout)}: uses the same jointly trained model, but decodes actions from the generated \panel at inference.
\item \textbf{Ours (Panel-Only)}: trains the unmodified video backbone with the video loss alone and decodes actions from the \panel.
\end{itemize}
Our panel-only model outperforms both OpenWAM (+2.9 overall) and the joint model under either readout (+3.4 over token readout, +3.6 over panel readout).
The gains are largest under sensor noise (+20.6 over OpenWAM) and camera viewpoint shifts (+4.1), suggesting that introducing an extra action module and non-visual loss degrades the visual robustness inherited from video pretraining.

\begin{figure}[t]
\centering
\includegraphics[width=\linewidth]{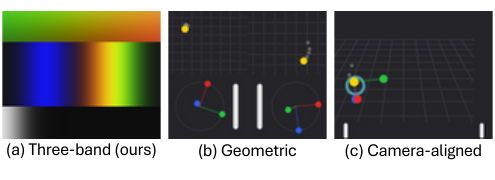}
\caption{\textbf{Comparison of action panel designs.} (a)~\textbf{3-Band (Ours)}: continuous orientation, position, and gripper bands. (b)~\textbf{Canonical Geometric}: orthographic views with 3D axis gizmos. (c)~\textbf{Camera-Aligned}: pose glyphs projected into the exterior camera's 2D image plane.}
\label{fig:panel_design_ablation}
\end{figure}

\begin{table}[t]
\centering\small
\setlength{\tabcolsep}{4.5pt}
\begin{tabular}{lcccc}
\toprule
 & \multicolumn{2}{c}{VAE Error} & \multicolumn{2}{c}{LIBERO-Plus (\%)} \\
\cmidrule(lr){2-3}\cmidrule(lr){4-5}
Panel Design & Pos. & Rot. & Total & Camera \\
\midrule
Camera-Aligned & 4.3\,mm & 2.10$^\circ$ & 55.6 & 2.9 \\
Canonical Geometric & 3.2\,mm & \textbf{0.38$^\circ$} & 69.8 & 33.6 \\
\textbf{3-Band (Ours)} & \textbf{3.1\,mm} & 0.94$^\circ$ & \textbf{72.0} & \textbf{38.1} \\
\bottomrule
\end{tabular}
\caption{\textbf{Ablation on action panel visual design} (VAE reconstruction error and full LIBERO-Plus success rate \%).}
\label{tab:design_main}
\end{table}

\paragraph{Action panel representation design.}
We next compare our 3-band canonical representation against 2 alternative visual encodings rendered into the same tile and trained identically (\cref{fig:panel_design_ablation}, \cref{tab:design_main}), as well as a coordinate-frame variant:
\begin{itemize}
\item \textbf{Canonical Geometric}: renders top and side orthographic views of the tool center point with 3D orientation gizmos in the robot base frame.
\item \textbf{Camera-Aligned}: projects the pose glyphs into the exterior camera's 2D image plane, analogous to Action Images~\cite{zhen2026actionimages}.
\item \textbf{Relative Position}: encodes positions in our 3-band panel relative to the initial end-effector position rather than in the static robot base frame.
\end{itemize}
Under camera viewpoint perturbations, Camera-Aligned collapses to 2.9\% success (vs.\ 38.1\% for our 3-band panel, and 55.6\% vs.\ 72.0\% overall), because small generative errors in 2D image-plane coordinates translate into large 3D trajectory drifts when camera viewpoints change.
Moreover, our 3-band encoding outperforms Canonical Geometric (+2.2 overall and +4.5 on Camera perturbations; \cref{tab:design_main}), indicating that spatially smooth, full-width band profiles are substantially easier for the video diffusion backbone to denoise than sparse geometric primitives.
Finally, encoding positions in the static robot base frame outperforms Relative Position (+4.0 on the LIBERO-Plus shard under standard instructions, 88.1\% vs.\ 84.1\%).

%% file: sec/5_analysis.tex
\section{Discussion}
\label{sec:discussion}

\begin{figure}[t]
\centering
\includegraphics[width=\linewidth]{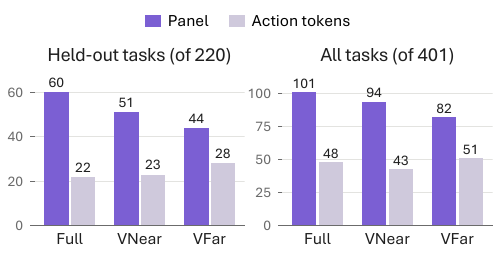}
\caption{\textbf{Held-out skills on FLUX~3}: RoboLab successes after 1M training windows. VNear: DROID without place-on-object (the held-out skill); VFar: without wiping, sweeping and pouring.}
\label{fig:skills}
\end{figure}

\subsection{Held-out skills}
\label{sec:disc:skills}
A WAM's main asset is the prior its backbone learns from video pretraining. We ask whether the action representation changes how well a policy draws on this prior: the panel keeps actions in the video modality, whereas action tokens add a modality that must be learned from robot data.
We test this on FLUX~3, the video backbone of FLUX~3 Action~\cite{bfl2026flux3action}. We choose it because FLUX~3 Action, a 7B WAM built on it, was among the strongest WAMs on the RoboLab leaderboard~\cite{robolab2026} at the time of our experiments, so differences between action representations on this backbone are measurable there.
From the released base we fine-tune two readouts on DROID: T, FLUX~3 Action's official action-token recipe, and P, panel-only, with the banded panel as a vertical strip in the canvas's padding column.
Each is trained on Full, on VNear without any \emph{place-on-object} episode, and on VFar without wiping, sweeping and pouring, and evaluated in RoboLab after 1M training windows (401 episodes per model, 220 of them on 11 held-out place-on-object tasks).

With the same data, the panel readout succeeds about twice as often as the action tokens (\cref{fig:skills}; 101 vs.\ 48 of 401 episodes on Full, 94 vs.\ 43 on VNear, 82 vs.\ 51 on VFar). It also generalizes better to the held-out skill: P-VNear, trained without any identified place-on-object demonstrations, succeeds on 51 of the 220 held-out episodes, against 22 for T-Full, which was trained on them. The panel thus appears to draw on the video-pretraining prior more efficiently.

\subsection{Attention maps}
\label{sec:disc:attn}

\begin{figure}[t]
\centering
\includegraphics[width=\linewidth]{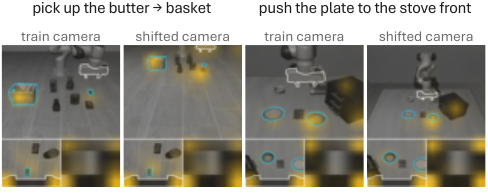}
\caption{\textbf{Where the panel looks}: attention of the predicted panel tokens (layers 10--15) on two LIBERO-Plus states under the training and a shifted camera. Cyan: task objects; white: gripper.}
\label{fig:attn}
\end{figure}

To see what the panel draws on, we recorded the self-attention of our model's future panel tokens on 480 states from its LIBERO-Plus rollouts on 80 camera-shift tasks, each rendered with the training and the shifted camera (\cref{fig:attn}).

\paragraph{Task content, not image positions.}
Most of the panel's attention stays within the panel (60\%), 11\% goes to a single scene-independent sink token, and the cameras receive the rest (external 19\%, wrist 10\%), where it concentrates on the gripper and the target objects even after fixed positional preferences are removed (1.36$\times$ their share, 1.75$\times$ in layers 10--15), and this does not change when the camera moves. The panel thus reads the task content wherever it appears in the image.
This alone does not explain its robustness to camera shifts, however: the action tokens of the jointly trained model (\cref{tab:tokens}) and a camera-aligned panel attend just as selectively and stably, yet for the same state the camera-aligned panel's decoded trajectory moves 2.5$\times$ more when only the camera changes (62 vs.\ 25\,mm). This suggests that the robustness comes mainly from the canonical, camera-independent frame of what the panel writes, rather than from where the model looks.

\paragraph{Each band follows its own motion.}
Split by band, the panel's attention is factorized: each band attends mostly to the same band across frames (42--49\% of its attention, against 2--11\% to each other band). How a band uses its own history depends on whether the quantity it encodes is about to change. When the predicted chunk opens or closes the gripper, the gripper band moves about 7 points of attention from its current frame to its future frames and looks slightly more at the wrist view, where the contact is visible; large translations shift the position band in the same way (2 points), and large rotations the orientation band (1.5 points), while the bands whose quantity stays constant attend more to their current frame.
This pattern resembles how a video model treats a scene---carry over what persists, generate what changes---applied separately to each pose component, which the patch-aligned bands allow.

\subsection{Limitations}
\label{sec:limitations}
The panel draws measured states in the conditioning frames but commanded targets in the predicted ones, and the two diverge whenever the controller lags or the robot is in contact. The model has to absorb this gap implicitly, and data that record only measured states, as on Galbot, teach where the robot ended up rather than what it was commanded to do.
Relatedly, the panel encodes poses and gripper openings but not forces, which may explain why contact-rich, long-horizon tasks such as sweeping remain hard for all models.
Decoding also relies on accurate kinematics and a consistent base frame for each embodiment, and further degrees of freedom such as the elbow, the torso or dexterous fingers would need a richer panel. Most comparisons use one training seed.

%% file: sec/6_conclusion.tex
\section{Conclusion}
\label{sec:conclusion}
We presented the \emph{\panel}, a canonical pixel representation that formulates robot manipulation as pure video generation.
By rendering proprioceptive states and future 6-DoF end-effector trajectories into a 3-band tile inside the video canvas, our panel-only model keeps pretrained video generators unmodified during embodied post-training and decodes actions analytically without separate action modules.
This unified visual interface survives video autoencoder compression with millimeter-level accuracy and enables joint co-training across 9 heterogeneous single-arm, bimanual, and handheld datasets.
Experiments on LIBERO-Plus, 9 real-world Franka and Galbot tasks, and held-out skill learning demonstrate consistent gains in visual robustness and sample efficiency over existing VLA and WAM baselines.

%% file: sec/X_suppl.tex
\clearpage
\maketitlesupplementary

\section{Panel encoding details}
\label{sec:supp:panel}
\paragraph{Design rationale.}
A video autoencoder (\eg the Wan2.2 VAE, with $16\times 16$ spatial and $4\times$ temporal compression and a $2\times 2$ DiT patch size, or $32\times 32$ pixels per DiT token) acts as a lossy spatio-temporal low-pass filter that introduces spatial blurring, boundary ringing, and global brightness or contrast shifts. If robot actions were encoded as sparse keypoints or uniform color blocks, spatial blurring would smear out peak locations while slight color shifts would bias the decoded coordinates across the entire frame. To make our pixel representation resilient to VAE compression without any learned encoder or decoder, we follow three design principles: (i)~\textbf{patch and latent-grid alignment}, partitioning the $128\times 160$ single-arm tile into three horizontal bands of $32/64/32$ rows that align strictly with the $32\times 32$ DiT patch grid (and $16/32/16$ rows per bimanual sub-panel aligned with the $16\times 16$ VAE latent grid) to prevent cross-band feature mixing; (ii)~\textbf{smooth full-width spatial profiles}, spreading each pose component across the full tile width $w$ at frequencies well below the VAE's Nyquist limit; and (iii)~\textbf{over-determined geometric decoding}, recovering each degree of freedom by fitting an analytical parametric model across hundreds of pixels so that global brightness shifts, contrast scaling, and localized pixel noise cancel out. All panel rendering and decoding code is pure NumPy/SciPy with no learned parameters; the panel is rendered after camera color augmentation and is never augmented itself.

\paragraph{Orientation band.}
Encoding 3D orientation as a flat RGB color would leave all pixels identical, making the readout vulnerable to per-frame color drift and unable to enforce orthogonality. Instead, we turn rotation decoding into a spatially distributed point-cloud alignment problem. A synthetic pinhole camera with fixed intrinsics, scaled to the band size, assigns each pixel $(u,v)$ a fixed unit ray $\mathbf{r}_{u,v}\propto\big((u-c_x)/f_x,\,(v-c_y)/f_y,\,1\big) \in \mathbb{S}^2$. Because the rays span a 2D field of view, they form a non-collinear vector field that uniquely determines 3D rotation. Rotating the ray field by $\mathbf{R}_k \in \mathrm{SO}(3)$ produces a smooth RGB gradient:
\begin{equation}
\mathbf{c}_{u,v}^{\text{rot}} = \frac{1}{2}\big(\mathbf{R}_k \mathbf{r}_{u,v} + \mathbf{1}\big) \in [0,1]^3.
\end{equation}
To decode, we drop a boundary margin of $1/8$ of the rows and $1/32$ of the columns (discarding patch borders most affected by VAE ringing), map the generated colors back to 3D directions $\hat{\mathbf{d}}_{u,v}=2\hat{\mathbf{c}}_{u,v}^{\text{rot}}-\mathbf{1}$, and solve iteratively reweighted orthogonal Procrustes over $\mathrm{SO}(3)$ in closed form via SVD (\cref{eq:band_rot,eq:decode_rot}, with determinant correction):
\begin{equation}
\hat{\mathbf{R}}_k = \arg\min_{\mathbf{R}\in\mathrm{SO}(3)} \sum_{u,v} w_{u,v} \big\lVert \hat{\mathbf{d}}_{u,v} - \mathbf{R}\mathbf{r}_{u,v} \big\rVert_2^2.
\end{equation}
Projecting onto $\mathrm{SO}(3)$ via SVD guarantees a valid orthogonal rotation matrix even when the generated colors are slightly distorted, while four rounds of Huber-style reweighting, $w_{u,v}=\min\!\big(1,\tau_r/\lVert\hat{\mathbf{d}}_{u,v}-\mathbf{R}\,\mathbf{r}_{u,v}\rVert_2\big)$ with $\tau_r$ set to $1.5\times$ the median residual, automatically suppress outlier pixels corrupted by VAE compression.

\paragraph{Position band.}
To achieve sub-pixel (millimeter-level) position accuracy, we encode each Cartesian coordinate as the horizontal peak location of a wide 1D Gaussian profile rather than as a pixel intensity value (\cref{eq:band_pos}). Each coordinate $p_{k,c}$ ($c\in\{x,y,z\}$) is normalized to $\bar{p}_{k,c}=\big((p_{k,c}-c_c)/a_c+1\big)/2\in[0,1]$ using the workspace bound center $c_c$ and half-width $a_c$, and drawn in color channel $c$ (R, G, B for $x, y, z$) as a 1D horizontal Gaussian repeated identically across every row $v$ of the band:
\begin{equation}
c_{u,v,c}^{\text{pos}} = \alpha_p + \beta_p \exp\!\left(-\frac{(u - \mu_c)^2}{2\sigma^2}\right), \quad c \in \{x,y,z\},
\end{equation}
with peak center $\mu_c=w(0.15+0.7\,\bar{p}_{k,c})$, width $\sigma=0.1\,w$, and $(\alpha_p, \beta_p) = (0.08, 0.84)$ for a band of width $w$. Each parameter choice serves a specific purpose: (i)~repeating the 1D profile across all rows $v$ provides vertical redundancy, allowing the decoder to take the vertical median over the inner rows of each channel to reject localized 2D artifacts; (ii)~setting a wide standard deviation $\sigma = 0.1w$ (16 pixels on a 160-pixel tile, spanning two $8\times 8$ VAE latent cells) ensures the profile is smooth enough to survive VAE downsampling and enables sub-pixel peak localization; (iii)~constraining $\mu_c \in [0.15w, 0.85w]$ and intensities to $[0.08, 0.92]$ keeps the Gaussian bell away from image borders and prevents pixel saturation clipping at $0$ or $1$; and (iv)~fitting the curve at decoding time with free center $\mu_c$, width $\sigma$, amplitude $\beta_p$, and baseline $\alpha_p$ via bounded soft-$\ell_1$ robust least squares makes the recovered position $\hat{\mu}_c$ invariant to VAE spatial blurring (which broadens $\sigma$) and global brightness/contrast shifts (which scale $\alpha_p$ and $\beta_p$).

\paragraph{Gripper band.}
Similarly, encoding the continuous gripper closure $1 - g_k \in [0,1]$ ($0$ open, $1$ closed) as a uniform gray level would be sensitive to brightness drift, whereas a hard binary step edge would suffer from Gibbs ringing under VAE compression. We therefore render gripper closure as the horizontal inflection point $\mu_g$ of a smooth grayscale sigmoid profile repeated across all rows $v$ (\cref{eq:band_grip}):
\begin{equation}
\mathbf{c}_{u,v}^{\text{grip}} = \alpha_g + \beta_g \operatorname{sigmoid}\!\left(-\frac{u - \mu_g}{\tau}\right)\mathbf{1},
\end{equation}
with center $\mu_g=w\big(0.10+0.80(1 - g_k)\big)$, transition width $\tau = 0.045w$, and intensity bounds $(\alpha_g, \beta_g) = (0.05, 0.90)$. Decoding the median profile across rows and channels with free $(\mu_g, \tau, \alpha_g, \beta_g)$ yields a VAE round-trip gripper error of at most $0.002$ (\cref{tab:roundtrip}).

\paragraph{Validity and bounds.}
A frame is valid if the rotation fit's RMS residual is below 0.15 and every profile fit converges with RMS residual below 0.075, contrast above 0.12 and its center inside the band. In our default canonical base-frame representation, workspace bounds are set to the extrema of the end-effector positions over the whole dataset plus a 2\% margin, never per sample; the relative-position variant uses $\pm0.4$\,m on every axis. Positions outside the bounds are clipped.

\paragraph{From panels to commands.}
Across benchmarks, the panel operates in one of two coordinate conventions (\cref{sec:method:panel}), each paired with a deterministic trajectory tracker at inference:
\begin{itemize}
\item \textbf{Canonical base frame (LIBERO / LIBERO-Plus):} Positions and orientations are expressed in the fixed robot base frame. A LIBERO delta action $(\Delta\mathbf{p},\mathbf{r})$ issued at the measured pose $(\mathbf{p},\mathbf{R})$ sets the operational-space goal $\mathbf{p}+0.05\,\mathrm{clip}(\Delta\mathbf{p})$ and $\mathrm{Exp}(0.5\,\mathrm{clip}(\mathbf{r}))\,\mathbf{R}$; the panel draws this goal. At inference, each decoded goal $(\mathbf{p}^\ast,\mathbf{R}^\ast)$ is converted back into the native delta action from the measured pose $(\mathbf{p},\mathbf{R})$ as $\Delta\mathbf{p}=(\mathbf{p}^\ast-\mathbf{p})/0.05$ and $\mathbf{r}=\mathrm{Log}(\mathbf{R}^\ast \mathbf{R}^\top)/0.5$, clipped to $[-1,1]$.
\item \textbf{Window-relative position (DROID, RoboLab, Franka, and Galbot):} To unify single-arm, bimanual, mobile, and handheld platforms without a shared base origin, positions in the predicted window are expressed relative to the measured end-effector position in the conditioning frame ($\mathbf{p}_{t+k} - \mathbf{p}_t \in [-0.4, 0.4]^3$\,m per arm, while orientations remain in the canonical robot frame). At inference, adding the current measured position $\mathbf{p}_t$ recovers the absolute target trajectory, which is tracked via inverse kinematics and the robot's joint controller (\cref{sec:supp:real}).
\end{itemize}
In all settings, an invalid decoded goal is skipped and its neighbors are interpolated (linear in position, geodesic in rotation); after the last valid goal the target is held, and if no goal in the chunk is valid the robot holds its current state.

\paragraph{Two arms and other canvases.}
A two-arm tile stacks two $64{\times}160$ sub-panels, halving the band heights from $32/64/32$ to $16/32/16$ rows. In a controlled test that renders the same single-arm DROID windows at half height ($64{\times}160$ vs.\ full $128{\times}160$), halving the vertical resolution adds only 0.6\,mm of position error ($3.70 \rightarrow 4.30$\,mm) and $0.55^\circ$ of rotation error ($1.25^\circ \rightarrow 1.80^\circ$); similarly, on FastUMI (\cref{tab:roundtrip}), the two-arm subset reconstructs to $4.29$\,mm and $2.03^\circ$ vs.\ $3.32$\,mm and $1.28^\circ$ on the one-arm subset. For FLUX~3~\cite{bfl2026flux3action}, whose $544{\times}736$ DROID canvas keeps its three cameras in the left 640 columns, the same codec is transposed into a $544{\times}96$ vertical strip in the right-hand padding column: three 32-pixel columns for orientation, position, and gripper, with 544 instead of 160 pixels of travel.

\paragraph{Alternative panel designs.}
In \cref{sec:exp:ablation} (\cref{fig:panel_design_ablation,tab:design_main}), we compare our 3-Band encoding against two alternative visual designs rendered into the same tile. The \emph{Canonical Geometric} panel draws the tool center point as a disc in two orthographic views of the robot base frame (top and side, with a 0.1\,m grid and a trail of earlier frames), the orientation as projected 3D axis gizmos, and the gripper opening as two finger bars. The \emph{Camera-Aligned} panel draws the pose with the same glyphs projected into the exterior camera's 2D image plane, scaled to the tile, plus the shadow of the tool center point on the table plane to provide depth cues; both rendering and decoding require camera extrinsics and intrinsics. After passing through the Wan2.2 VAE, 4.4\% of the Camera-Aligned panel's frames are undecodable, whereas all frames of the Canonical Geometric and 3-Band panels decode cleanly (\cref{tab:design_main}). In an oracle replay of 120 LIBERO demonstrations with VAE-decoded endpoints, the Canonical Geometric panel loses nothing against exact endpoints (111/120 each), the world-frame 3-Band panel loses 5 episodes (106/120), and the Camera-Aligned panel loses 20 episodes (91/120), confirming that both canonical encodings are nearly lossless on ground-truth panels, whereas our spatially smooth 3-Band profiles are substantially easier for the video diffusion backbone to denoise during closed-loop policy generation (\cref{tab:design_main}).

\begin{table}[ht]
\centering\small
\setlength{\tabcolsep}{3.5pt}
\resizebox{\linewidth}{!}{%
\begin{tabular}{llcc}
\toprule
 & & \multicolumn{2}{c}{VAE action reconstruction error} \\
\cmidrule(lr){3-4}
Dataset & Coordinate frame & Pos.\ error (mm) & Rot.\ error ($^\circ$) \\
\midrule
DROID & relative pos. & 3.70 & 1.25 \\
FastUMI, one arm & relative pos. & 3.32 & 1.28 \\
FastUMI, two arms & relative pos. & 4.29 & 2.03 \\
AgiBot World (two arms) & relative pos. & 1.44 & 0.95 \\
InternData-A1 Franka & relative pos. & 3.09 & 0.91 \\
RH20T, configuration 5 & relative pos. & 1.14 & 0.56 \\
Galaxea Open-World & relative pos. & 2.00 & 1.30 \\
RoboMIND Franka & relative pos. & 3.82 & 1.27 \\
RoboMIND UR5e & relative pos. & 3.86 & 1.21 \\
\midrule
LIBERO & canonical base & 3.21 & 0.91 \\
LIBERO & relative pos. & 4.14 & 0.91 \\
Franka FR3 (real-world) & relative pos. & 2.83--3.15 & 0.98--1.12 \\
Galbot G1 (real-world, two arms) & relative pos. & 2.49--2.73 & 1.21--1.63 \\
\bottomrule
\end{tabular}}
\caption{\textbf{VAE round-trip action reconstruction error}: ground-truth action $\rightarrow$ rendered panel $\rightarrow$ Wan2.2 VAE encode \& decode $\rightarrow$ analytically decoded action (\cref{fig:bands}), reporting mean position error (mm) and rotation error ($^\circ$) between the ground-truth actions and the final decoded actions across the future steps of each window (120 windows per dataset). The conditioning frame, which the VAE encodes alone, has only 0.7\,mm error; gripper round-trip error is at most 0.002, and 0\% of frames are undecodable across all datasets.}
\label{tab:roundtrip}
\end{table}

\begin{figure}[t]
\centering
\includegraphics[width=\linewidth]{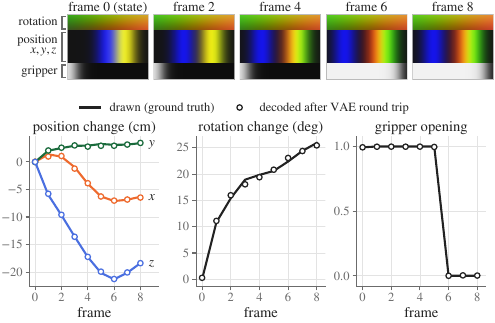}
\caption{\textbf{The action panel of one training window.} Top: every other frame (conditioning frame 0 and predicted frames 2, 4, 6, and 8 of an 8-step window) of a LIBERO demonstration (``pick up the black bowl next to the plate and place it on the plate''). The orientation band changes color as the gripper turns, the $x$, $y$ and $z$ Gaussians (red, green and blue channels) move as it descends, and the gripper edge jumps to the right when it closes at frame 6. Bottom: the position and rotation changes (relative to frame 0) and gripper opening decoded from the tile after the canvas went through the Wan2.2 VAE (circles), against the drawn trajectory (lines). Over the predicted frames the decoded position is off by 2.3\,mm on average (at most 4.5\,mm) and the rotation by 1.0$^\circ$; the gripper opening is off by less than 0.01. Without the VAE, decoding is exact to 0.1\,mm.}
\label{fig:bands}
\end{figure}

\section{Embodied post-training mixture}
\label{sec:supp:mixture}
\paragraph{Mixture proportions and trajectory cleaning.}
Sampling weights in \cref{tab:mixture} are defined over recorded duration rather than raw frame counts so that high-frame-rate datasets are not oversampled, and are balanced across morphologies and scene diversity rather than proportional to raw hours. In particular, while AgiBot World Beta accounts for 61\% of total duration (2,604\,h), its trajectories come from slower, repetitive dual-arm tasks in a few environments, whereas DROID (285\,h) spans hundreds of real-world scenes. We therefore assign 62\% of the sampling weight to diverse single-arm tabletop manipulation (DROID 37\%, InternData-A1 10\%, RoboMIND Franka/UR5e 10\%, and RH20T 5\%), 23\% to bimanual manipulation (AgiBot World 15\% and Galaxea 8\%), and 15\% to in-the-wild handheld manipulation (FastUMI).

Every source goes through the same automated trajectory cleaning pass on each arm's measured end-effector trajectory in the canonical robot coordinate frame. A step is flagged if the pose is non-finite or more than 2\,m from the frame origin; if the tool center point moves by more than 5\,cm in one step and by more than 8$\times$ the median step of the surrounding steps (tracking relocalization or spliced recordings), or rotates by more than 30$^\circ$ in one step; or if the pose of every arm stays exactly constant for 10 or more steps (a sensor stall; an idle arm of a two-arm robot holding still does not count). An episode is cut at every flagged step and its longest clean stretch is kept if it still holds one full training window; otherwise the episode is dropped. Two sources deviate: DROID starts from an already filtered release~\cite{ye2026dreamzero} (successful, language-annotated episodes with idle segments removed), and for RH20T the frozen-pose rule is disabled because the arm stands still during every grasp. The pass removes little data, \eg keeping 98\% of AgiBot World and 95\% of the RH20T steps.
\begin{table}[ht]
\centering\small
\resizebox{\linewidth}{!}{%
\begin{tabular}{lrr}
\toprule
Dataset source & Cleaned duration (h) & Sampling weight (\%) \\
\midrule
DROID (Franka, real) & 285 & 37\% \\
FastUMI (handheld) & 439 & 15\% \\
AgiBot World Beta (dual-arm) & 2,604 & 15\% \\
InternData-A1 (Franka, sim) & 682 & 10\% \\
Galaxea Open-World (dual-arm, mobile) & 73 & 8\% \\
RH20T, configuration 5 (Franka) & 90$^\ast$ & 5\% \\
RoboMIND Franka (3 RGB) & 27 & 4.5\% \\
RoboMIND UR5e & 34 & 4\% \\
RoboMIND Franka (1 RGB, Franka hand) & 9 & 1.5\% \\
\bottomrule
\end{tabular}}
\caption{\textbf{Embodied post-training mixture} (4,243 cleaned hours across 9 sources; sampling weight denotes the share of training windows). $^\ast$Counted once per camera view (15.6\,h of unique trajectories across 6 fixed views).}
\label{tab:mixture}
\end{table}

\paragraph{Effect of multi-dataset embodied post-training.}
Because the \panel maps single-arm, bimanual, and handheld trajectories into a unified pixel format, our model can be co-trained across all 9 heterogeneous sources with the video loss alone before downstream task fine-tuning. \Cref{tab:pretrain_ablation} compares our model fine-tuned with vs.\ without this multi-dataset panel co-training under the exact same downstream fine-tuning budget:
\begin{itemize}
\item \textbf{Simulation (LIBERO-Plus):} Across the 1,003-task LIBERO-Plus benchmark (\cref{tab:main}), multi-dataset panel co-training improves downstream success after 20 epochs of fine-tuning from 82.4\% to \textbf{88.1\%} (+5.7 points).
\item \textbf{Real-world transfer (Franka and Galbot):} The gains from 9-source panel co-training are even larger in the real world, where downstream demonstrations are scarce (20--40 per task; \cref{tab:real}). Across the 6 single-arm Franka tasks (120 trials), multi-dataset co-training boosts average success from 58.3\% (70/120 trials) to \textbf{75.8\%} (91/120 trials, +17.5 points). Across the 3 bimanual Galbot tasks (60 trials), it nearly triples average success from 20.0\% (12/60) to \textbf{58.3\%} (35/60, +38.3 points: Air fryer $5\% \rightarrow 65\%$, Bread to tray $55\% \rightarrow 100\%$, Sweep $0\% \rightarrow 10\%$).
\end{itemize}

\begin{table}[ht]
\centering\small
\setlength{\tabcolsep}{5pt}
\resizebox{\linewidth}{!}{%
\begin{tabular}{lccc}
\toprule
 & \multicolumn{3}{c}{Downstream closed-loop success rate (\%)} \\
\cmidrule(lr){2-4}
Initialization before task fine-tuning & LIBERO-Plus & Franka (6 tasks) & Galbot (3 tasks) \\
\midrule
w/o multi-dataset panel co-training & 82.4 & 58.3 & 20.0 \\
\textbf{w/ 9-source panel co-training (Ours)} & \textbf{88.1} & \textbf{75.8} & \textbf{58.3} \\
\bottomrule
\end{tabular}}
\caption{\textbf{Ablation on 9-source embodied post-training} (closed-loop success rate \%). Comparing our panel-only model fine-tuned with vs.\ without multi-dataset panel co-training on LIBERO-Plus (\cref{tab:main}), the 6 real-world Franka tasks (120 trials, \cref{tab:real}), and the 3 bimanual Galbot tasks (60 trials, \cref{tab:real}).}
\label{tab:pretrain_ablation}
\end{table}

\section{Evaluation protocols and baseline reproduction}
\label{sec:supp:protocols}
To ensure a controlled comparison, all models---ours and external baselines---are evaluated through the same unified evaluation pipeline and environment clients. Each external baseline is wrapped in a thin server that invokes the authors' official inference code with their released checkpoints and hyperparameters. For Fast-WAM and Cosmos Policy, we verified that the server wrapper and the authors' standalone inference script produce bit-identical action outputs on the same inputs, and our pipeline closely reproduces the originally published benchmark numbers across all tested models (\cref{tab:harness}).
\begin{itemize}
\item \textbf{LIBERO-Plus}~\cite{liberoplus2025}: one trial per task, with a maximum horizon of 600 steps (700 for LIBERO-Long). Paired comparisons across baselines use shard 0 of 10 (1,003 tasks, every 10th task across all 7 perturbation families). Our models replan every 10 steps.
\item \textbf{RoboLab}~\cite{robolab2026}: the DROID simulation setup at 15\,Hz; an episode terminates upon reaching the task's success condition or its upstream time limit (up to 300\,s). Every policy executes its full 32-step chunk (2.13\,s) open loop before the next query under the held-out-skill evaluation protocol (\cref{sec:supp:atomic}), with identical seeded scenes across all compared models.
\end{itemize}

\begin{table}[ht]
\centering\small
\setlength{\tabcolsep}{4pt}
\begin{tabular}{llcc}
\toprule
 & & \multicolumn{2}{c}{Success rate (\%)} \\
\cmidrule(lr){3-4}
Model & Benchmark & Reproduced & Published \\
\midrule
Fast-WAM~\cite{yuan2026fastwam} & LIBERO-Plus & 71.7 & 70.8 \\
\pizerofive~\cite{pi2025pi05} & LIBERO-Plus & 85.6 & 85.7 \\
Cosmos Policy~\cite{kim2026cosmospolicy} & LIBERO-Plus & 81.5 / 86.1$^\dagger$ & 79.7--82.4 \\
\bottomrule
\end{tabular}
\caption{\textbf{Baseline reproduction check} (closed-loop success rate \%): external models evaluated in our unified evaluation pipeline (1,003-task shard) vs.\ their originally published numbers ($^\dagger$Cosmos Policy scores 81.5\% under the default raw prompt strings used in prior reports and 86.1\% under the standard LIBERO task instructions used in \cref{tab:main,tab:libero_plus_breakdown}).}
\label{tab:harness}
\end{table}

\section{Additional LIBERO-Plus results}
\label{sec:supp:more}
\begin{figure*}[t]
\centering
\includegraphics[width=\linewidth]{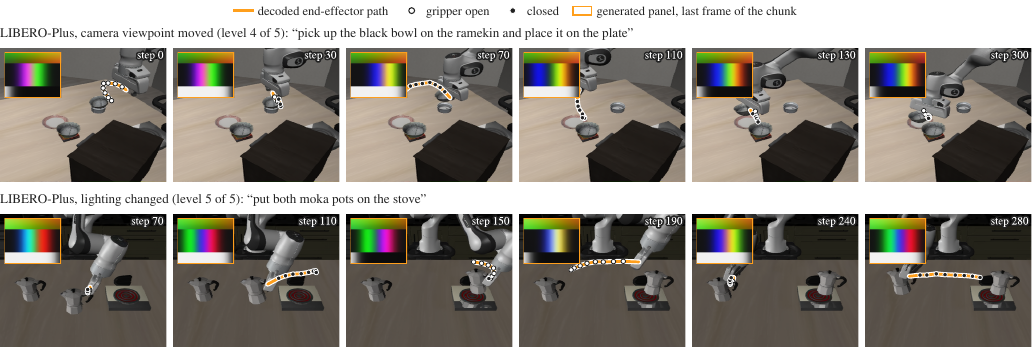}
\caption{\textbf{Qualitative simulation rollouts on LIBERO-Plus.} Our pure-video Wan2.2-5B model on LIBERO-Plus under a camera shift (level 4, top) and a lighting change (level 5, bottom). Each cell shows the observed frame, the end-effector path decoded from the generated panel, and the generated panel.}
\label{fig:rollouts_supp}
\end{figure*}

\begin{table*}[t]
\centering\small
\setlength{\tabcolsep}{5pt}
\begin{tabular}{lcccccccc}
\toprule
 & \multicolumn{8}{c}{LIBERO-Plus closed-loop success rate (\%)} \\
\cmidrule(lr){2-9}
Model & Camera & Robot & Noise & Layout & Background & Light & Language & \textbf{Total} \\
\midrule
Fast-WAM~\cite{yuan2026fastwam} & 48.8 & 78.7 & 73.9 & 77.6 & 65.4 & 94.8 & 67.3 & 71.7 \\
OpenWAM~\cite{openwam2026alpha} & 54.4 & 96.8 & 65.8 & \textbf{89.5} & 91.6 & 99.1 & 83.7 & 81.7 \\
VPP2~\cite{guo2026vpp2} & 66.9 & 92.3 & 72.0 & 86.2 & 87.9 & 96.5 & \textbf{92.2} & 84.0 \\
\pizerofive~\cite{pi2025pi05} & 73.1 & 78.7 & 91.9 & 85.5 & 96.3 & 96.5 & 83.7 & 85.6 \\
Cosmos Policy~\cite{kim2026cosmospolicy} & \textbf{79.4} & 72.9 & \textbf{96.9} & 86.2 & 86.0 & \textbf{100.0} & 85.0 & 86.1 \\
Ours (Relative Position) & 58.8 & 98.7 & 78.9 & 86.8 & 94.4 & 93.0 & 85.0 & 84.1 \\
\textbf{Ours (3-Band, Canonical Base)} & 65.6 & \textbf{100.0} & 91.3 & 86.8 & \textbf{97.2} & \textbf{100.0} & 82.4 & \textbf{88.1} \\
\midrule
\textbf{Ours (Full 10,030-task benchmark)} & 70.8 & 98.6 & 87.6 & 86.7 & 98.0 & 99.5 & 83.2 & \textbf{88.3} \\
\bottomrule
\end{tabular}
\caption{\textbf{Per-category breakdown on LIBERO-Plus} (closed-loop success rate \% with standard LIBERO task instructions across the 7 perturbation families: Camera viewpoint, Robot initial state, Sensor noise, Object layout, Background texture, Lighting, and Language). Top: paired evaluation on the 1,003-task shard (\cref{tab:main}). Bottom: our primary model evaluated across all 10,030 tasks.}
\label{tab:libero_plus_breakdown}
\end{table*}

\paragraph{LIBERO-Plus per-category breakdown.}
\Cref{tab:libero_plus_breakdown} breaks down the LIBERO-Plus results of \cref{tab:main} across all 7 perturbation families (\cref{fig:rollouts_supp} shows qualitative rollouts). Compared to OpenWAM on the same Wan2.2-5B backbone, our 3-Band panel-only model improves most strongly on Sensor noise (+25.5 points, 91.3\% vs.\ 65.8\%), Camera viewpoint shifts (+11.2 points, 65.6\% vs.\ 54.4\%), and Background changes (+5.6 points, 97.2\% vs.\ 91.6\%), while achieving 100.0\% on Robot initial-state perturbations (155/155 tasks, outperforming all VLA and WAM baselines). Encoding positions in the static robot base frame outperforms the relative-position variant by +4.0 points overall (88.1\% vs.\ 84.1\%, $p{=}3{\times}10^{-5}$), with the advantage concentrated in Sensor noise (+12.4) and Camera shifts (+6.8), where an explicit base-frame anchor in the conditioning panel helps disambiguate visual perturbations. Across the full 10,030-task benchmark, our model reaches \textbf{88.3\%}, closely matching the 88.1\% shard evaluation.

\section{Real-robot details}
\label{sec:supp:real}
\paragraph{Franka hardware and deployment.} The single-arm platform is a Franka FR3 in the DROID configuration~\cite{khazatsky2024droid} equipped with a Robotiq 2F-85 parallel gripper, two external ZED~2i stereo cameras, and a wrist-mounted ZED~Mini camera. Demonstrations are stored in LeRobot v3 format at 15\,Hz, recording measured 7-DoF joint angles, gripper widths, and commanded targets across the 6 tabletop tasks (20 demonstrations per task, 120 in total; \cref{sec:exp:real,tab:real_tasks}). Forward kinematics from the recorded joint angles matches the controller-logged Cartesian end-effector pose to within 0.11\,mm on average (at most 0.24\,mm), and the flange-to-fingertip transform (a 180$^\circ$ rotation about $z$ and 169.9\,mm translation along $z$) is applied at deployment. Both external cameras remain fixed across episodes; we place the external camera covering the full tabletop ($256\times 320$) at the top of the $384\times 320$ canvas, the wrist camera ($128\times 160$) at the bottom left, and the $128\times 160$ \panel at the bottom right. Through the Wan2.2 VAE, ground-truth panels across the Franka tasks reconstruct to 2.83--3.15\,mm in position and 0.98--1.12$^\circ$ in rotation (\cref{tab:roundtrip}). On 1 RTX PRO 5000 GPU, an inference query takes 597\,ms on the server (738\,ms median round-trip from the robot).

\paragraph{Galbot hardware and deployment.} The bimanual platform is a Galbot G1 with two 7-DoF arms and binary parallel grippers (0.1\,m opening), a stereo head camera (left RGB stream) and two Intel RealSense D405 wrist cameras; the wheeled chassis is locked and the leg and head joints are held at fixed poses. Demonstrations are stored in LeRobot v2.1 format at 15\,Hz and record 16-D measured states (both arms' 7-DoF joint angles and gripper openings), using the future measured states in the prediction window as the target poses (\cref{sec:limitations}). We use 100 training and 6 validation demonstrations across the 3 bimanual tasks (\cref{tab:real_tasks}): Air fryer (30 + 2), Bread to tray (40 + 2 demonstrations collected across 8 tabletop objects including bread, where the right arm grasps the object and hands it over to the left arm; evaluated on the bread handover in \cref{tab:real_tasks}), and Sweep (30 + 2). On the $384\times 320$ canvas, the head camera fills the top $256\times 320$ region, the two wrist cameras share the bottom-left $128\times 160$ tile side by side, and the bottom-right $128\times 160$ tile stacks the two arms' $64\times 160$ sub-panels (left arm on top), encoding positions relative to each arm's initial pose in the window. Through the Wan2.2 VAE, ground-truth panels reconstruct to 2.49--2.73\,mm in position and 1.21--1.63$^\circ$ in rotation (\cref{tab:roundtrip}). Because computing the torso pose from the leg encoders via the nominal URDF introduces a static offset of $\sim$40\,cm, all end-effector poses are expressed relative to the torso frame reported by the robot's TF tree (fitted from camera extrinsics per episode for training and read live at deployment). The policy server converts the decoded flange trajectories into 15\,Hz joint targets via damped least-squares inverse kinematics (damping $10^{-2}$, warm-started from the measured joints) and returns 32-step joint chunks; the robot client clamps targets to joint limits and verifies initial-step continuity and joint velocities before executing the chunk. On 1 RTX PRO 5000 GPU, a query takes 0.65\,s on the server (0.63\,s video generation, 0.01\,s inverse kinematics) and 0.7--0.8\,s round trip.

\paragraph{Training efficiency and real-world task specifications.}
On both robots, our panel-only model is fine-tuned from the 9-source co-trained Wan2.2-5B backbone using the video flow-matching loss alone at global batch 64 on 8 H100 GPUs with learning rate $10^{-4}$ and cosine decay: 12 epochs (9,198 updates) on Franka and 8 epochs (5,336 updates) on Galbot. Because the \panel is embedded directly inside the existing $384\times 320$ video canvas, our model introduces zero additional visual tokens and zero extra parameters over the 5.0B video generator (whereas the OpenWAM baseline adds a separate proprioceptive encoder and action expert module). \Cref{tab:real_tasks} summarizes the language instructions, demonstration counts, and evaluation criteria for all 9 real-world tasks.

\begin{table*}[t]
\centering\small
\setlength{\tabcolsep}{4pt}
\resizebox{\linewidth}{!}{%
\begin{tabular}{llcp{6.2cm}p{5.8cm}}
\toprule
Platform & Task & Train demos & Language instruction & Success criterion \\
\midrule
Franka (1-arm) & Tissue & 20 & ``Pull one tissue out of the tissue pack.'' & Grasps the exposed tissue tip and pulls a sheet completely out of the pack. \\
Franka (1-arm) & Plates & 20 & ``Stack the two side plates onto the center plate.'' & Sequentially picks up both side plates and stacks them stably atop the center plate. \\
Franka (1-arm) & Bread & 20 & ``Pick up the slice of bread, insert it upright into the toaster slot, and release it.'' & Grasps the bread slice, aligns it with the narrow slot, inserts it upright, and releases. \\
Franka (1-arm) & Rice cooker & 20 & ``Close the rice cooker lid and press the start button.'' & Pushes the hinged lid down until latched and presses the front start button. \\
Franka (1-arm) & Keyboard & 20 & ``Press the target key on the keyboard.'' & Positions the fingertip above the specified keycap and depresses it cleanly without slipping. \\
Franka (1-arm) & Fold clothes & 20 & ``Grasp the cloth on the table and fold it.'' & Grasps the corner/edge of the cloth, lifts and folds it across onto the opposite half. \\
\midrule
Galbot (2-arm) & Air fryer & 30 & ``Open the air fryer, put the carrot in, and close the air fryer.'' & Pulls open the air-fryer drawer, places the carrot inside the basket, and pushes the drawer shut. \\
Galbot (2-arm) & Bread to tray & 40 & ``Pick up the bread with the right arm, pass it to the left arm, and place it on the tray.'' & Right arm grasps the object, hands it to the left arm in mid-air, and left arm places it on the tray. \\
Galbot (2-arm) & Sweep & 30 & ``Use the brush and dustpan to sweep the trash on the table into the dustpan.'' & Coordinates both arms to hold the dustpan flush with the table and sweep all four objects inside. \\
\bottomrule
\end{tabular}}
\caption{\textbf{Real-world task specifications} across the 6 single-arm Franka tasks and 3 bimanual Galbot tasks (\cref{sec:exp:real,tab:real}; each Galbot task also has 2 validation demonstrations). Each task is evaluated for 20 trials per policy over matched initial object placements.}
\label{tab:real_tasks}
\end{table*}

\section{Held-out-skill study}
\label{sec:supp:atomic}
\paragraph{Splits and instruction-based skill classification.}
To evaluate how well each action representation draws on the video-pretraining prior (\cref{sec:disc:skills}), we construct a controlled skill-holdout benchmark on DROID~\cite{khazatsky2024droid} and RoboLab~\cite{robolab2026} using the FLUX~3~\cite{bfl2026flux3action} video backbone. We select \emph{place-on-object}---stacking a grasped object atop another small, movable object (\eg stacking bowls, placing a butter pack atop a raisin box, or stacking Rubik's cubes), which requires aligning the release pose to the target object's 3D bounds and height---as the held-out target skill. From the filtered DROID dataset~\cite{khazatsky2024droid,ye2026dreamzero} (53,994 training episodes after excluding 3,345 episodes without informative instructions and holding out 300 clean \emph{place-on-object} episodes as an open-loop \textbf{Probe} set plus 300 seen \emph{put-in} episodes as an open-loop \textbf{Control} set), we build three training splits:
\begin{itemize}
\item \textbf{Full} (53,994 episodes): retains all verified training demonstrations.
\item \textbf{VNear} (48,929 episodes; 9.4\% of episodes, 11.2\% of frames removed): removes all identified \emph{place-on-object} demonstrations while retaining kinematically near neighbor skills that share a grasp--transport--release motion without stacking onto a movable object (\eg placing items onto flat tabletops or shelves, or unstacking), testing whether the policy can compose the missing skill from video priors and near neighbors.
\item \textbf{VFar} (49,980 episodes; 7.4\% of episodes, 10.4\% of frames removed): retains all \emph{place-on-object} demonstrations but removes a comparable volume of kinematically distant, unrelated skills (wiping, sweeping, and pouring) to serve as a matched-volume control against dataset-size effects.
\end{itemize}
Demonstrations are partitioned into skill categories from their natural-language task instructions by two large language models (DeepSeek v4 flash and v4 pro), which agree on 98.4--98.7\% of episodes (Cohen's $\kappa = 0.87\text{--}0.93$). An episode is excluded from VNear if either model labels it as \emph{place-on-object} (supplemented by a keyword screen on ambiguous verbs). On a 300-episode hand-labeled audit set, the classifier achieves 93.7\% accuracy (281/300, recalling 28 of 30 \emph{place-on-object} episodes); on a separate random sample of 434 filtered VNear training episodes, 0 episodes were \emph{place-on-object}, bounding any residual skill leak in VNear below 0.9\% (95\% upper confidence bound).

\paragraph{Training.} Both readouts start from the pretrained FLUX~3 video backbone (\texttt{flux-3-action-base}) and use the official open-source trainer~\cite{bfl2026flux3action} (FSDP2, power EMA 0.10). Each update uses 512 windows (33 frames at 15\,Hz, 32 future steps); we evaluate the checkpoints after 1,000 and 2,000 updates (0.5M and 1M windows).
\begin{itemize}
\item \textbf{T} is the official action-token recipe~\cite{bfl2026flux3action}: 32 joint-action tokens and a state token are denoised with the video, and the action loss is weighted 50$\times$.
\item \textbf{P} draws the 32 future end-effector poses (position relative to frame 0, within $\pm$0.4\,m per axis) into three vertical bands next to the cameras, and is trained with the video loss only.
\end{itemize}

\begin{table}[t]
\centering\small
\setlength{\tabcolsep}{3pt}
\resizebox{\linewidth}{!}{%
\begin{tabular}{lcccc}
\toprule
 & \multicolumn{2}{c}{Probe pos.\ error (mm)} & \multicolumn{2}{c}{Control pos.\ error (mm)} \\
\cmidrule(lr){2-3}\cmidrule(lr){4-5}
Model & 0.5M & 1M & 0.5M & 1M \\
\midrule
T (tokens), VNear & 76.4 & 68.5 & 72.9 & 62.9 \\
T (tokens), VFar  & 75.5 & 66.8 & 72.2 & 63.7 \\
T (tokens), Full  & 73.8 & 65.8 & 72.3 & 63.7 \\
P (panel), VNear  & \textbf{65.9} & 65.5 & \textbf{65.8} & 62.7 \\
P (panel), VFar   & 67.8 & 64.0 & 67.6 & 61.3 \\
P (panel), Full   & 67.3 & \textbf{63.1} & 66.2 & \textbf{61.1} \\
\midrule
no motion & 99.5 & 99.5 & 113.1 & 113.1 \\
\bottomrule
\end{tabular}}
\caption{\textbf{Open-loop end-effector position error} (mm, mean over 32 predicted steps = 2.1\,s; 300 windows $\times$ 4 samples; lower is better) of the token (\textbf{T}) and panel (\textbf{P}) readouts on the FLUX~3 backbone after 0.5M and 1M training windows (``no motion'': baseline error of holding the frame-0 pose stationary).}
\label{tab:atomic_openloop}
\end{table}

\paragraph{Open-loop evaluation.}
\begin{itemize}
\item \textbf{P vs.\ T} (0.5M and 1M windows). After 0.5M windows, \textbf{P} reduces the position error by 6.5--10.5\,mm on the held-out probe and 4.6--7.1\,mm on the control set across all three splits (\cref{tab:atomic_openloop}). After 1M windows, \textbf{P} remains 2.7--3.0\,mm more accurate than \textbf{T} on the held-out probe (winning 172--186 of the 300 probe windows), and \textbf{P-VNear} without any identified \emph{place-on-object} training data matches \textbf{T-Full} trained on the full dataset (65.5 vs.\ 65.8\,mm).
\item \textbf{Skill-specific cost} at 1M windows, measured as a difference-in-differences: the (VNear $-$ VFar) error gap on the held-out probe minus the same gap on the control.
  \begin{itemize}
  \item \textbf{T}: suffers a statistically significant skill-specific degradation (+2.5\,mm mean across the 32-step chunk and +6.4\,mm, 95\% CI [1.1, 12.1] at the final step where the object is placed vs.\ T-VFar; +3.5\,mm [0.6, 6.6] mean and +6.9\,mm [1.2, 12.9] final step vs.\ T-Full).
  \item \textbf{P}: exhibits virtually zero skill-specific degradation (+0.0\,mm [$-$2.9, 2.8] mean and +0.8\,mm [$-$3.9, 5.7] final step vs.\ P-VFar; +0.7\,mm [$-$2.0, 3.2] mean and +2.3\,mm [$-$2.5, 6.8] final step vs.\ P-Full), indicating that the pixel representation transfers the placement motion from video priors and near skills without requiring direct supervision on the held-out skill.
  \end{itemize}
\end{itemize}

\begin{table}[t]
\centering\small
\setlength{\tabcolsep}{3pt}
\resizebox{\linewidth}{!}{%
\begin{tabular}{lcccc}
\toprule
 & \multicolumn{4}{c}{Closed-loop successes (episodes)} \\
\cmidrule(lr){2-5}
Model (1M windows) & held-out & near & control & all \\
 & /220 & /81 & /100 & /401 \\
\midrule
T (tokens), VNear & 23 & 15 & 5 & 43 \\
T (tokens), VFar  & 28 & 16 & 7 & 51 \\
T (tokens), Full  & 22 & 19 & 7 & 48 \\
P (panel), VNear  & 51 & 24 & \textbf{19} & 94 \\
P (panel), VFar   & 44 & \textbf{29} & 9 & 82 \\
P (panel), Full   & \textbf{60} & 27 & 14 & \textbf{101} \\
\bottomrule
\end{tabular}}
\caption{\textbf{RoboLab closed-loop evaluation, held-out-skill protocol} (number of successful episodes after 1M training windows; 11 held-out \emph{place-on-object} tasks $\times$ 20 seeds, 27 near tasks $\times$ 3 seeds, 20 control tasks $\times$ 5 seeds; identical scenes for all models). The panel readout (\textbf{P}) succeeds about twice as often as the token readout (\textbf{T}) trained on the same data across all splits.}
\label{tab:atomic_closedloop}
\end{table}

\paragraph{Closed-loop evaluation on RoboLab.}
Applying the same instruction classifier to all three prompt variants of each of the 120 RoboLab tasks (verified against each task's simulator success predicate) partitions the benchmark into 11 \textbf{held-out} \emph{place-on-object} tasks, 27 \textbf{near} tasks (placing onto flat surfaces/shelves or unstacking), and 82 \textbf{control} tasks (such as putting items into open bins or reorienting objects). Our evaluation protocol runs all 11 held-out tasks $\times$ 20 seeds (220 episodes), all 27 near tasks $\times$ 3 seeds (81 episodes), and a fixed subset of 20 control tasks $\times$ 5 seeds (100 episodes), totaling 401 seeded episodes per model rendered at 720p with the reference UniPC sampler (4 steps, shift 5, video CFG 4, and action CFG 1 for \textbf{T}; 32-step chunk tracked via client-side inverse kinematics).
Across all three splits at 1M training windows (\cref{tab:atomic_closedloop}), the panel readout \textbf{P} nearly doubles the closed-loop success count of the action-token readout \textbf{T} trained on identical data: 101 vs.\ 48 on Full ($2.1\times$), 94 vs.\ 43 on VNear ($2.2\times$), and 82 vs.\ 51 on VFar ($1.6\times$). On the 220 held-out \emph{place-on-object} episodes, \textbf{P-VNear}---trained without any identified \emph{place-on-object} demonstrations---succeeds in 51 episodes, more than doubling \textbf{T-Full} (22 episodes, $p{<}10^{-4}$), which was trained on all 5,065 demonstrations of the skill, while \textbf{P-Full} reaches 60/220.

\section{Attention maps}
\label{sec:supp:attn}
\begin{figure*}[t]
\centering
\includegraphics[width=\linewidth]{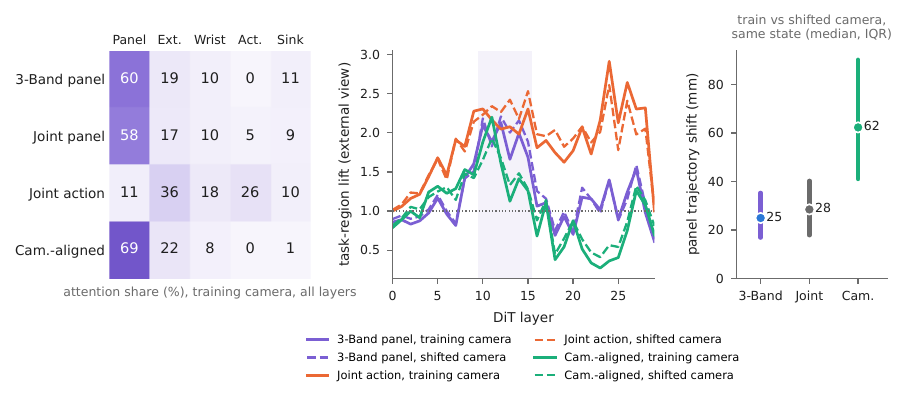}
\caption{\textbf{Attention analysis} on the 480 probe states: \emph{(left)} how the attention of the predicted panel tokens (\texttt{3-Band panel}, \texttt{Joint panel}, \texttt{Cam.-aligned}) and the Joint model's action tokens (\texttt{Joint action}; \texttt{Act.} denotes attention to action tokens, which is 0 for panel-only models) splits over the canvas; \emph{(middle)} the per-layer task-region area lift on the external camera view under the training and shifted cameras; and \emph{(right)} how far the decoded 3D panel trajectory moves when only the camera viewpoint changes (median and interquartile range across states).}
\label{fig:attn_supp}
\end{figure*}

\paragraph{Observation heatmaps and task-region lift.}
In the main text, \cref{fig:attn} visualizes where the predicted panel tokens attend on the conditioning frame by averaging self-attention weights over DiT layers 10--15, attention heads, and denoising steps (min-max normalized within each view after removing the top-left sink token): under both the training camera and large LIBERO-Plus viewpoint shifts (up to $1.65\times$ camera zoom-out or $10^\circ$ pitch/yaw rotation), the highlighted attention follows the robot gripper (white outline) and target objects (cyan outline) across the image plane.
To quantify this selectivity across all 480 probe states (\cref{sec:disc:attn}, \cref{fig:attn_supp}), we use the simulator's ground-truth instance segmentation to label tokens covering the robot gripper and the task's objects of interest.
The \emph{task-region area lift} (labeled \emph{task-region lift} in \cref{fig:attn_supp}, middle) is the share of external-camera attention falling on the gripper and task objects divided by their pixel area share (where $1.0$ denotes uniform attention); for our 3-Band panel it peaks at $\sim$2.0 in DiT layers 10--15 and remains unchanged under shifted cameras (mean $1.29 \rightarrow 1.36$).
To remove fixed RoPE positional biases (\eg a preference for the upper half of the canvas, which lowers the unadjusted area lift of the Camera-Aligned panel in \cref{fig:attn_supp}, middle), we also compute the \emph{position-controlled lift}: the attention mass on the current state's task-object tokens divided by the average attention mass placed on those exact same grid coordinates across states from other tasks. Once fixed spatial preferences are factored out, task objects receive $1.36\times$ their baseline share across all 30 layers ($1.75\times$ in layers 10--15), and both our 3-Band panel and the Camera-Aligned panel exhibit the exact same position-controlled selectivity ($1.36\times$).
Crucially, \cref{fig:attn_supp} (right) reveals why our canonical 3-Band panel is far more robust to viewpoint shifts than the Camera-Aligned panel (\cref{tab:design_main}): when the same physical state is rendered from a shifted camera, the Camera-Aligned panel's decoded 3D trajectory shifts by a median of 62\,mm (36\% of path travel) vs.\ only 25\,mm (14\%) for our 3-Band panel ($p{=}2{\times}10^{-73}$). Robustness thus stems from writing actions in a camera-independent canonical frame rather than from where the model attends.

\paragraph{Per-band attention.}
To verify whether the 3 spatial bands operate as factorized channels inside the video transformer, we decompose the self-attention of the predicted panel tokens by band (\cref{tab:attn_bands}).
On the LIBERO canvas the panel occupies $4\times5$ tokens per latent frame: the orientation band is the top token row, the position band the two middle rows and the gripper band the bottom row. For each band we average the attention of its tokens in the two predicted latent frames over heads, the 10 denoising steps and all 30 layers, and sum it over the key regions in \cref{tab:attn_bands}: the same band in the current latent frame and in the predicted frames (totaling 42.5--49.3\% of attention), the other two bands combined (12.6--13.8\%, or 2--11\% to each individual non-query band), the external and wrist views, and the sink token. The motion at each state is taken from the chunk the model decoded there: translation is the net end-effector displacement over the chunk, rotation the angle between its first and last orientation, and a gripper event a flip of the gripper command within the chunk (58 of the 480 states, 56 of them closing). Large translations and rotations are the top third over the 480 states. The increase on the predicted frames holds with the shifted camera and in layers 10--15 for all three bands; so does the decrease on the current frame, except for the orientation band in layers 10--15. The changes in attention to the camera views are small and less consistent across cameras and layers. While one band moves its attention to its predicted frames, the other bands attend more to their current frame (\eg the position band +1.0 points during gripper events).

\begin{table}[ht]
\centering\small
\setlength{\tabcolsep}{3pt}
\resizebox{\linewidth}{!}{%
\begin{tabular}{lcccccc}
\toprule
 & \multicolumn{6}{c}{Attention share across key regions (\%)} \\
\cmidrule(lr){2-7}
 & \multicolumn{2}{c}{same band} & & & & \\
\cmidrule(lr){2-3}
Query band & current & predicted & other bands & external & wrist & sink \\
\midrule
orientation & 22.1 & 20.4 & 13.5 & 22.9 & 10.2 & 11.1 \\
position    & 16.9 & 32.4 & 13.8 & 17.4 &  9.7 &  9.9 \\
gripper     & 20.6 & 26.6 & 12.6 & 16.9 & 11.9 & 11.4 \\
\midrule
\multicolumn{7}{l}{\emph{Change when the band's own quantity changes ($\Delta$ percentage points, 95\% CI)}} \\
gripper, gripper event        & $-$7.6 [$-$8.1, $-$7.2] & +6.8 [6.3, 7.2] & -- & -- & +1.0 [0.8, 1.2] & -- \\
position, large translation   & $-$2.0 [$-$2.2, $-$1.7] & +1.6 [1.4, 1.8] & -- & -- & 0.0 [$-$0.1, 0.1] & -- \\
orientation, large rotation   & $-$1.1 [$-$1.6, $-$0.6] & +1.7 [1.2, 2.2] & -- & -- & +0.4 [0.2, 0.5] & -- \\
\bottomrule
\end{tabular}}
\caption{\textbf{Attention share of the predicted panel tokens by band} (our model, 480 states, training camera; \% of total attention; ``same band'' current + predicted sums to 42.5--49.3\%, and ``other bands'' sums over the two non-query bands, 2--11\% each). Top: attention distribution across key regions. Bottom: change in attention share ($\Delta$ percentage points) when the predicted chunk actively changes the band's quantity vs.\ when it remains nearly constant (95\% bootstrap CI over the 80 tasks).}
\label{tab:attn_bands}
\end{table}